\documentclass[11pt]{article}
\PassOptionsToPackage{table}{xcolor}
\usepackage[final]{acl}
\usepackage{times}
\usepackage{latexsym}
\usepackage[T1]{fontenc}
\usepackage[utf8]{inputenc}
\usepackage{microtype}
\usepackage{graphicx}
\usepackage{amsmath,amssymb}
\usepackage{booktabs}
\usepackage{algorithm}
\usepackage{algpseudocode}

\makeatletter
\newcommand{\FloatBarrier}{\par\begingroup\let\@elt\relax
  \edef\@tempa{\@botlist\@deferlist\@dbldeferlist}%
  \ifx\@tempa\@empty\else
    \ifx\@fltovf\relax
      \if@firstcolumn      \else\null\newpage\FloatBarrier\fi
    \else
      \newpage\let\@fltovf\relax\FloatBarrier
    \fi
  \fi\endgroup\suppressfloats[t]}
\makeatother

\newcommand{\ReserveText}[1]{\par
  \ifdim\dimexpr\pagegoal-\pagetotal\relax<#1\relax\newpage\fi}

\title{Letting LLMs' Own Predictions Guide Context Compression through Attention Write Projections}

\author{
  \textbf{Yong Zhang}\textsuperscript{1}, 
    \textbf{Zhuochun Li}\textsuperscript{2}, 
      \textbf{Kainan Liu}\textsuperscript{1}, 
      \textbf{Zhigen Li}\textsuperscript{1}, 
  \textbf{Ning Cheng}\textsuperscript{1,\textasteriskcentered},
  \\
  \textbf{Yun Zhu}\textsuperscript{1}, 
  \textbf{Yanmeng Wang}\textsuperscript{1}, 
  \textbf{Shaojun Wang}\textsuperscript{1}, 
  \textbf{Jing Xiao}\textsuperscript{1}, 
 \\
  \textsuperscript{1} Ping An Technology (Shenzhen) Co., Ltd., China\\
    \textsuperscript{2} University of Pittsburgh \\
    \texttt{zhangyong.chuck@gmail.com}
}

\begin{document}
\raggedbottom
\maketitle
\begingroup
\setlength{\dbltextfloatsep}{4pt plus 2pt minus 2pt}
\setlength{\dblfloatsep}{4pt plus 2pt minus 2pt}
\setlength{\textfloatsep}{4pt plus 2pt minus 2pt}
\setlength{\intextsep}{4pt plus 2pt minus 1pt}
\captionsetup{skip=3pt}
\setlength{\abovedisplayskip}{3pt plus 2pt minus 2pt}
\setlength{\belowdisplayskip}{3pt plus 2pt minus 2pt}
\begin{abstract}
Context compression shortens the inputs of large language models (LLMs) while preserving task-relevant information. Attention weights indicate where a model attends but reveal little about what it writes into the residual stream or how these writes relate to its prediction. Among sentences with similarly strong attention writes, we find that those more aligned with the model's prediction are more likely to contain supporting evidence. We propose WriteAlign, a training-free compressor that projects each write onto the gradient of the most likely next token's log probability with respect to the LM-head input. Since projections of either sign can capture evidence, WriteAlign sums their absolute values across heads and layers to avoid cancellation. Scoring requires one prefill per context window without backpropagation or decoding. At a 1,500-token budget, WriteAlign-4B ranks first on LongBench with two of three readers. With Qwen2.5-7B-Instruct, it reduces mean end-to-end time to first token (TTFT) by 15\% on 4K--32K inputs while scoring 37.23 versus 36.61 for full context.\footnote{Our code is available at \url{https://github.com/yzhangchuck/WriteAlign}.}
\end{abstract}

\begin{figure*}[t]
  \centering
  \includegraphics[trim=36bp 80bp 46bp 80bp,clip,width=\textwidth]{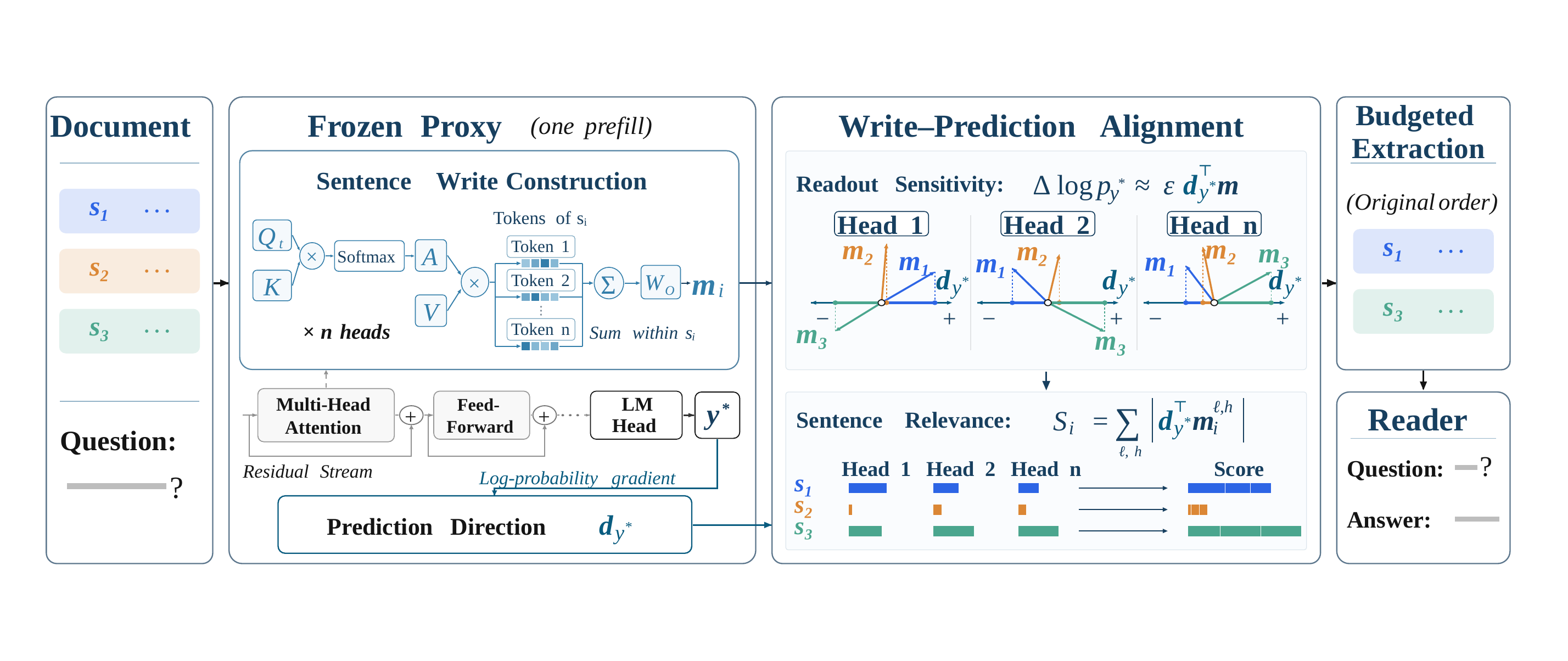}
\caption{\textbf{Overview of WriteAlign.} Sentence-level attention writes are projected onto the model's prediction direction. Absolute projections are summed across heads and layers to rank sentences for budgeted extraction.}
  \label{fig:method}
\end{figure*}

\hypertarget{introduction}{%
\section{Introduction}\label{introduction}}

Large language models (LLMs) increasingly rely on extensive contextual information to perform knowledge-intensive tasks, ranging from retrieval-augmented question answering to long-document summarization \citep{jiang-etal-2024-longllmlingua,bai-etal-2024-longbench}. However, processing lengthy contexts incurs substantial computational costs, while irrelevant information can interfere with predictions \citep{yoran2024robust}. Context compression has therefore emerged as an effective strategy for improving inference efficiency by selectively retaining task-relevant information. A central challenge in context compression is determining which parts of the input are most informative for the task at hand.

Compressors estimate importance from token predictability \citep{li-etal-2023-compressing,jiang-etal-2023-llmlingua}, learned retention scores \citep{pan-etal-2024-llmlingua}, or query relevance \citep{liskavets2025cpc}. Others score text using attention weights \citep{choi-etal-2024-reading,zhao2025attncomp,fei2025ehpc,zhang2025sentinel}. Attention weights indicate where a head attends. The contribution of a sentence to the residual stream also depends on its value vectors and the head's output projection. We refer to this contribution as the \emph{sentence write}. Equally attended sentences can produce different writes \citep{kobayashi-etal-2020-attention}. Representing sentence contributions as vectors allows us to examine both their magnitude and their direction. In particular, equally strong writes may differ in their relevance to the model's prediction.

To assess this relevance, we draw on prediction attribution, which examines how internal representations contribute to a model's predictions \citep{ferrando-etal-2023-explaining,modarressi-etal-2023-decompx}. In context compression, however, the correct answer is unknown. After the model processes the context and the query, its next-token distribution may already reflect information gathered from relevant sentences. This raises a natural question: \textbf{can the model's own prediction guide the scoring of sentence writes?} On 2WikiMQA, we find that even among sentences with the strongest attention writes, those with higher prediction alignment are more likely to contain supporting evidence (Figure~\ref{fig:evidence_quintiles}). Shuffling prediction directions across questions reduces evidence selection performance for all three compressors (Table~\ref{tab:projection_control}).

Motivated by these findings, we propose \textbf{WriteAlign (Write--Prediction Alignment)}, a training-free context compression method. Our intuition is that a sentence is more likely to be relevant if the model's prediction is sensitive to its attention writes. WriteAlign approximates this sensitivity by projecting each write onto the gradient of the most likely next token's log probability with respect to the LM-head input. Since both positive and negative projections can capture supporting evidence, we sum their absolute values to avoid cancellation across heads and layers. The prediction direction admits a closed-form solution, enabling sentence scoring in a single prefill pass per context window without backpropagation or autoregressive decoding.

We evaluate WriteAlign on twelve LongBench tasks with three readers. At 1,500 tokens, WriteAlign achieves scores close to those of supervised Sentinel on matched backbones without compression-specific training. Under tighter budgets, WriteAlign-4B consistently outperforms Sentinel-8B with both Qwen readers. Different WriteAlign model sizes offer multiple trade-offs along the measured speed--accuracy frontier.

Our contributions are threefold:

\begin{itemize}
  \setlength{\itemsep}{1pt}\setlength{\parsep}{0pt}
  \item We identify \textbf{prediction alignment} as a signal for evidence selection beyond attention weights and write magnitude. Among sentences with similarly strong writes, those more aligned with the model's prediction are more likely to contain supporting evidence.

  \item We propose \textbf{WriteAlign}, a training-free compressor that sums absolute projections of head-wise writes onto the model's prediction direction. Its closed-form score requires one prefill per context window, without calibration data, backpropagation, or decoding.

  \item Across twelve LongBench tasks at a 1,500-token budget, \textbf{WriteAlign-4B ranks first with two of three readers}. With Qwen2.5-7B-Instruct, it reduces mean end-to-end time to first token (TTFT) by 15\% on 4K--32K inputs.
\end{itemize}

\hypertarget{writeprediction-alignment}{%
\section{WriteAlign}
\label{writeprediction-alignment}}
\label{sec:method}

Given a context $D=(s_1,\ldots,s_N)$, a query or instruction $q$, and a token budget $B$, WriteAlign selects a subset of sentences for a downstream reader while preserving their original order. As illustrated in Figure~\ref{fig:method}, WriteAlign extracts sentence-level attention writes and derives a prediction direction from a frozen LLM in a single prefill pass per context window. Their alignment determines sentence importance.

\subsection{Sentence-Level Attention Writes}

Attention weights characterize where a model attends but do not directly capture the information written into its residual stream. We therefore characterize each sentence by its vector contributions through individual attention heads.

Let $t$ index the last token of the fully formatted compressor prompt (Appendix~\ref{app:inference}), and $I_i$ denote the token positions of sentence $s_i$. At layer $\ell$ and attention head $h$, we define the sentence-level attention write as

\begin{equation}
\label{eq:write}
\mathbf{m}_i^{\ell,h}
=
W_O^{\ell,h}
\sum_{j\in I_i}
A_{tj}^{\ell,h}\mathbf{V}_j^{\ell,h}
\end{equation}

where $A_{tj}^{\ell,h}$ is the post-softmax attention weight from position $t$ to token $j$, $\mathbf{V}_j^{\ell,h}$ is the value vector of token $j$ used by head $h$, and $W_O^{\ell,h}$ is the corresponding output projection.

Unlike attention weights, sentence writes capture both the magnitude and orientation of a sentence's vector contributions to the residual stream. We retain these writes at the individual head level to examine their relationship with the model's prediction.

\subsection{Deriving the Prediction Direction}

To assess the predictive relevance of a sentence write, we ask how sensitive the model's current prediction is to changes in its hidden state. We define the prediction direction using the compressor's most likely first response token $y^*$. Let $\mathbf{u}_t$ denote the final normalized hidden state at position $t$. For each token $v\in\mathcal V$, the LM head computes a logit $z_v=\mathbf{w}_v^\top\mathbf{u}_t+b_v$ using output vector $\mathbf{w}_v$ and bias $b_v$. We set $p_v=\operatorname{softmax}(\mathbf z)_v$ and $y^*=\arg\max_v p_v$.

Holding $y^*$ fixed, we differentiate its log probability with respect to the LM-head input $\mathbf{u}_t$:
\begin{equation}
\label{eq:direction}
\begin{aligned}
\log p_{y^*}
&=z_{y^*}-\log\sum_{v\in\mathcal V}e^{z_v},\\
\mathbf{d}_{y^*}
&=\nabla_{\mathbf{u}_t}\log p_{y^*}\\
&=\mathbf{w}_{y^*}
-\frac{\sum_v e^{z_v}\mathbf{w}_v}{\sum_v e^{z_v}}\\
&=\mathbf{w}_{y^*}-\sum_v p_v\mathbf{w}_v
\end{aligned}
\end{equation}

The gradient $\mathbf{d}_{y^*}$ points in the direction of steepest increase in $\log p_{y^*}$. It contrasts the leading token's output vector with the probability-weighted mean of all output vectors. We can therefore compute it directly from the next-token probabilities and LM-head weights without a backward pass.

\subsection{Write--Prediction Alignment}

\textbf{Direct projection across layers.}
For a small perturbation $\epsilon\mathbf{m}$ at the LM-head input, a first-order Taylor expansion gives
\begin{equation}
\label{eq:readout-projection}
\begin{aligned}
&\log p_{y^*}(\mathbf{u}_t+\epsilon\mathbf{m})\\
&\quad\approx\log p_{y^*}(\mathbf{u}_t)
+\epsilon\mathbf{d}_{y^*}^{\top}\mathbf{m}
\end{aligned}
\end{equation}
Thus, $\mathbf{d}_{y^*}^{\top}\mathbf{m}$ measures the local sensitivity of the leading token's log probability to changes along $\mathbf{m}$.

An intermediate write enters the residual stream at layer $\ell$. Let $J_\ell=\partial\mathbf{u}_t/\partial\mathbf{r}_\ell$ denote the Jacobian from the residual state $\mathbf{r}_\ell$ at the injection site to $\mathbf{u}_t$, including subsequent layers and final normalization. We approximate the directional derivative given by the chain rule as follows:
\begin{equation}
\label{eq:direct-projection}
\underbrace{\mathbf{d}_{y^*}^{\top}J_\ell\mathbf{m}_i^{\ell,h}}_{\text{Exact local derivative}}
\quad\approx\quad
\underbrace{\mathbf{d}_{y^*}^{\top}\mathbf{m}_i^{\ell,h}}_{\text{Direct projection (ours)}}
\end{equation}
By projecting each write directly onto $\mathbf{d}_{y^*}$, we avoid propagating gradients through the Transformer. The resulting score measures alignment for sentence selection.

\textbf{Beyond the leading prediction.}
Different next-token candidates may be associated with complementary evidence. For each token $v$, let $\mathbf{d}_v=\nabla_{\mathbf{u}_t}\log p_v$. Since probabilities sum to one, $\sum_v p_v\mathbf{d}_v=\nabla_{\mathbf{u}_t}\sum_v p_v=\mathbf{0}$. Taking the inner product with any write $\mathbf{m}$ yields
\begin{equation}
\label{eq:competing}
-p_{y^*}\mathbf{d}_{y^*}^{\top}\mathbf{m}
=\sum_{v\neq y^*}p_v\mathbf{d}_v^{\top}\mathbf{m}
\end{equation}
When a write projects negatively onto $\mathbf{d}_{y^*}$, its projections onto alternative token directions have a positive probability-weighted sum. This relationship motivates retaining projections of both signs when scoring sentences. With two candidates, absolute projection and probability-weighted positive scoring yield identical within-window rankings (Appendix~\ref{app:binary}).

\textbf{Head-wise alignment scoring.}
Different heads can produce opposing projections for the same sentence. To prevent cancellation, we compute the importance score $S_i$ of sentence $s_i$ by summing absolute projections across heads and layers:
\begin{equation}
\label{eq:rwu}
S_i=\sum_{\ell,h}
\left|\mathbf{d}_{y^*}^{\top}\mathbf{m}_i^{\ell,h}\right|
\end{equation}
For a nonzero direction $\mathbf{d}$ and write $\mathbf{m}\neq\mathbf{0}$, each term decomposes as
\begin{equation}
\label{eq:decomposition}
|\mathbf{d}^{\top}\mathbf{m}|
=\|\mathbf{d}\|_2
\underbrace{\|\mathbf{m}\|_2}_{\text{Write magnitude}}
\underbrace{|\cos(\mathbf{d},\mathbf{m})|}_{\text{Prediction alignment}}
\end{equation}
Since $\|\mathbf{d}_{y^*}\|_2$ is constant across sentences within a context window, each write contributes to the score through two factors. \emph{Write magnitude} measures the strength of the write, and \emph{prediction alignment} measures its absolute cosine similarity with the prediction direction. Even writes of equal magnitude can therefore contribute differently to sentence importance.

\subsection{Budgeted Sentence Selection}

Given a token budget $B$, we greedily select sentences in descending order of their importance scores from Equation~\eqref{eq:rwu}, skipping those that exceed the remaining budget. We restore the selected sentences to their original order and pass them to the reader together with the original query or instruction. Algorithm~\ref{alg:rwu} summarizes the complete procedure.

\hypertarget{experimental-setup}{%
\section{Experimental Setup}\label{experimental-setup}}

\label{sec:setup}

\begin{table*}[!t]
\centering\fontsize{8.5}{9}\selectfont\renewcommand{\arraystretch}{.90}\setlength{\tabcolsep}{4pt}
\begin{tabular}{@{}l*{9}{r}@{}}\toprule
 & \multicolumn{4}{c}{English} & \multicolumn{4}{c}{Chinese} & \\
\cmidrule(lr){2-5}\cmidrule(lr){6-9}
Method & Single-doc & Multi-doc & Summ. & EN Avg. & Single-doc & Multi-doc & Summ. & ZH Avg. & Macro\\\midrule
\multicolumn{10}{l}{\textit{Reader: Qwen2.5-7B-Instruct}}\\
Full Context & 41.98 & 45.97 & 26.84 & 38.26 & 61.80 & 17.51 & 15.69 & 31.67 & 36.61\\
\midrule
LongLLMLingua & 31.85 & 42.16 & 25.28 & 33.10 & 40.90 & 17.35 & 11.90 & 23.38 & 30.67\\
LLMLingua-2 & 28.36 & 27.97 & 24.88 & 27.07 & 41.94 & 17.21 & 14.30 & 24.48 & 26.43\\
CPC & 38.73 & 42.38 & 24.75 & 35.29 & 55.65 & 15.17 & 12.34 & 27.72 & 33.40\\
EHPC & 40.35 & 47.95 & 25.61 & 37.97 & 61.32 & 16.04 & 12.97 & 30.11 & 36.01\\
Sentinel-0.5B & 38.99 & 45.08 & 26.00 & 36.69 & 61.66 & 17.53 & 10.42 & 29.87 & 34.99\\
Sentinel-8B & \textbf{42.43} & \underline{48.65} & \textbf{27.86} & \textbf{39.65} & 62.25 & 17.94 & \textbf{14.66} & 31.61 & \textbf{37.64}\\
\midrule
\rowcolor{black!6}
\textbf{WriteAlign (0.5B)} & 40.12 & 44.27 & 25.30 & 36.56 & 61.41 & 17.90 & 11.13 & 30.15 & 34.96\\
\rowcolor{black!6}
\textbf{WriteAlign (4B)} & 40.06 & \textbf{49.42} & \underline{27.72} & \underline{39.07} & \underline{62.47} & \underline{18.10} & \underline{14.57} & \underline{31.71} & \underline{37.23}\\
\rowcolor{black!6}
  \textbf{WriteAlign (8B)} & \underline{41.54} & 47.36 & 27.45 & 38.78 & \textbf{63.13} & \textbf{19.34} & 14.30 & \textbf{32.26} & 37.15\\
\midrule
\multicolumn{10}{l}{\textit{Reader: DeepSeek-V4.1-Flash-1214}}\\
Full Context & 48.70 & 65.12 & 27.56 & 47.13 & 65.73 & 17.18 & 13.90 & 32.27 & 43.41\\
\midrule
LongLLMLingua & 37.34 & 52.06 & 25.25 & 38.22 & 40.94 & 16.94 & 11.18 & 23.02 & 34.42\\
LLMLingua-2 & 32.49 & 43.36 & 24.55 & 33.47 & 46.38 & 19.00 & 13.94 & 26.44 & 31.71\\
CPC & 43.45 & 57.15 & 26.61 & 42.40 & 59.00 & 16.31 & \textbf{14.43} & 29.91 & 39.28\\
EHPC & 45.94 & \underline{65.52} & 27.93 & 46.47 & 64.57 & 16.97 & 14.09 & 31.88 & 42.82\\
Sentinel-0.5B & 44.67 & 57.84 & 27.79 & 43.43 & 66.49 & 17.85 & 13.97 & 32.77 & 40.77\\
Sentinel-8B & 46.81 & 64.24 & \textbf{28.55} & 46.53 & 65.55 & 17.47 & 14.36 & 32.46 & 43.02\\
\midrule
\rowcolor{black!6}
\textbf{WriteAlign (0.5B)} & 44.84 & 56.74 & 27.08 & 42.89 & \underline{66.57} & \underline{19.50} & 14.09 & \underline{33.39} & 40.51\\
\rowcolor{black!6}
\textbf{WriteAlign (4B)} & \textbf{48.00} & \textbf{65.77} & \underline{28.07} & \textbf{47.28} & \textbf{66.67} & 18.02 & 14.32 & 33.00 & \textbf{43.71}\\
\rowcolor{black!6}
\textbf{WriteAlign (8B)} & \underline{47.62} & 64.79 & 27.54 & \underline{46.65} & 66.12 & \textbf{20.06} & \underline{14.41} & \textbf{33.53} & \underline{43.37}\\
\bottomrule\end{tabular}
\caption{LongBench at a 1,500-token document budget. Macro weights all nine English and three Chinese tasks equally. Bold and underline mark the two highest reported compressor scores per column and reader.}\label{tab:main}
\end{table*}

\textbf{Datasets and Metrics.} We evaluate on 2,350 examples across nine English and three Chinese LongBench tasks covering single-document QA, multi-document QA, and summarization \citep{bai-etal-2024-longbench}. We use the official task-specific metrics and report the unweighted mean of the twelve task scores (Macro).

\textbf{Readers and Compression Budgets.} We evaluate Qwen2.5-7B-Instruct, DeepSeek-V4.1-Flash-1214, and Qwen3.5-9B with a 1,500-token document budget. We also test both Qwen readers at 500 and 1,000 tokens. See Appendix~\ref{app:protocol} for reader settings and Appendix~\ref{app:budget} for task-level results.

\textbf{Compressors and Baselines.} In Table~\ref{tab:main}, WriteAlign-0.5B, WriteAlign-4B, and WriteAlign-8B use Qwen2.5-0.5B-Instruct \citep{qwen2024technical}, Qwen3.5-4B, and Llama-3.1-8B-Instruct, respectively. The 0.5B and 8B variants share their backbones with Sentinel-0.5B and Sentinel-8B, respectively, and EHPC also uses Llama-3.1-8B-Instruct. We also evaluate Qwen2.5 (1.5B, 3B), Qwen3.5 (0.8B, 2B), and Llama-3.2 (1B, 3B). The six baselines in Table~\ref{tab:main} include three attention-based compressors (EHPC, Sentinel-0.5B, and Sentinel-8B) \citep{fei2025ehpc,zhang2025sentinel}, the contrastive sentence selector CPC \citep{liskavets2025cpc}, and two token-level compressors (LongLLMLingua and LLMLingua-2) \citep{jiang-etal-2024-longllmlingua,pan-etal-2024-llmlingua}. Full Context serves as a reference. All attention-based methods use their native input windows. For the scoring ablations (Section~\ref{sec:alignment_beyond_magnitude}), we also evaluate Raw Attention, which sums attention weights over each sentence's tokens across all heads in the full-attention layers.

\textbf{Efficiency Evaluation.} We measure end-to-end time to first token (TTFT) on a single NVIDIA RTX 5090, including compression and reader inference through the first generated token. We use Qwen2.5-7B-Instruct and a 1,500-token document budget for 300 inputs spanning 4K--32K tokens. We separately measure compression latency and peak GPU memory usage.

\begin{figure*}[!t]
\centering
\includegraphics[trim=12bp 8bp 7bp 6bp,clip,width=\textwidth]{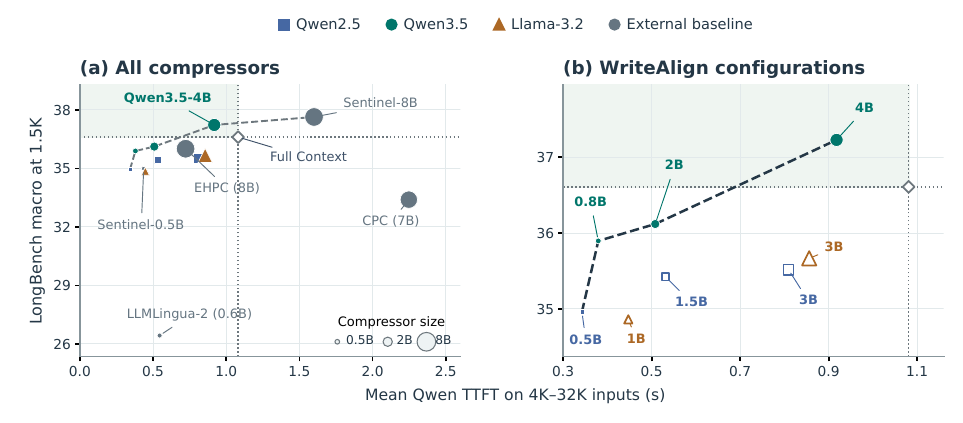}
\caption{Speed and accuracy for eight WriteAlign backbones and baselines with Qwen2.5-7B-Instruct at 1,500 tokens. TTFT averages three equally sized length bins spanning 4K--32K (300 documents). Macro covers 2,350 LongBench examples. Marker area indicates parameter count. The dashed line connects non-dominated points.}\label{fig:cost}
\end{figure*}

\section{Results}
\label{results}

\subsection{Effectiveness Across Readers}
\label{longbench-results-across-readers}

\textbf{WriteAlign is competitive with supervised compressors.} At 1,500 tokens, WriteAlign-4B achieves the highest LongBench macro score with DeepSeek and Qwen3.5-9B and ranks second with Qwen2.5-7B-Instruct (Tables~\ref{tab:main} and~\ref{tab:qwen35_9b_tasks}). On matched backbones, WriteAlign stays within 0.5 macro points of supervised Sentinel across all three readers without compression-specific training or calibration. WriteAlign-8B also scores higher than EHPC with all three readers on the same Llama-3.1-8B-Instruct backbone (Table~\ref{tab:longbench_paired}).

\textbf{WriteAlign performs particularly well on multi-document QA.} With Qwen2.5-7B-Instruct, WriteAlign-4B raises the English multi-document QA average from 45.97 with Full Context to 49.42. The largest gain comes from MuSiQue (+7.13 points), where WriteAlign-4B also scores higher than every external baseline across all three readers (Appendix~\ref{app:budget}). The English single-document QA average declines relative to Full Context. This contrast suggests that prediction-guided selection may be especially useful when evidence is spread across documents.

\subsection{Performance under Varying Token Budgets}
\label{performance-by-document-budget}

\textbf{Tighter budgets favor WriteAlign-4B over Sentinel-8B.} With Qwen2.5-7B-Instruct, WriteAlign-4B trails Sentinel-8B by 0.41 macro points at 1,500 tokens but leads by 3.00 points at 500 tokens (Tables~\ref{tab:qwen_tasks} and~\ref{tab:qwen_tasks_500}). With Qwen3.5-9B, WriteAlign-4B already leads at 1,500 tokens and widens its lead as the budget shrinks (Table~\ref{tab:qwen35_9b_tasks}). For both readers, the advantage is statistically significant at 500 and 1,000 tokens (Appendix~\ref{app:longbench_stats}).

\textbf{The effect of compression varies across tasks.} With Qwen2.5-7B-Instruct, WriteAlign-4B and WriteAlign-8B both exceed Full Context on average across the eight QA tasks at every tested budget (Figure~\ref{fig:budget}). Reducing the budget from 1,500 to 500 tokens raises their average scores on the four multi-document QA tasks by 2.44 and 2.19 points, respectively, while all baselines in Figure~\ref{fig:budget} decline. These gains offset losses on single-document QA, keeping overall QA scores stable. Summarization scores decline for both compressors (Appendix~\ref{app:budget}).

\begin{figure*}[!tp]
\centering
\includegraphics[trim=14bp 7bp 8bp 4bp,clip,width=\textwidth]{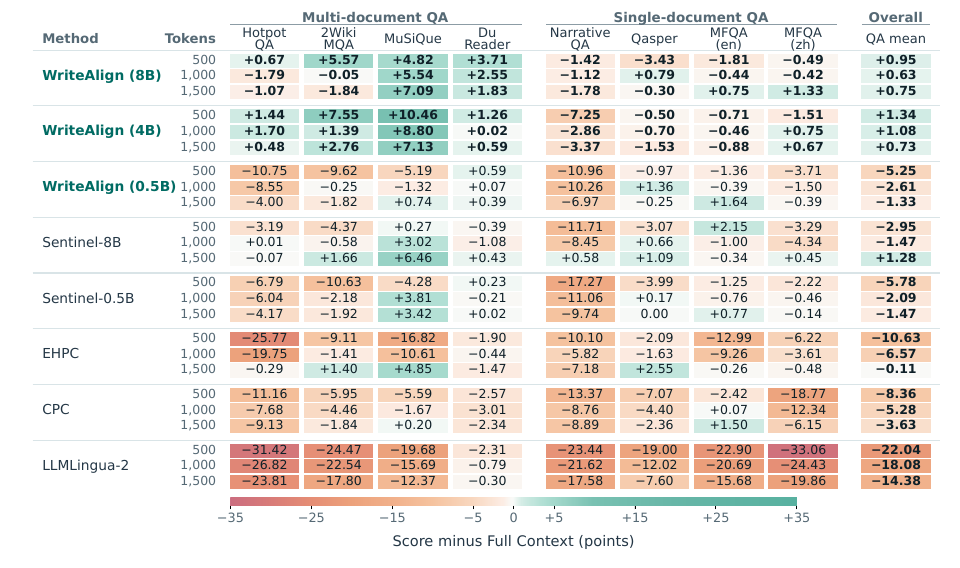}
\caption{QA score differences relative to Full Context across document budgets with Qwen2.5-7B-Instruct. The last column reports the average difference across eight LongBench QA tasks.}
\label{fig:budget}
\end{figure*}

\subsection{Effectiveness--Efficiency Trade-off}
\label{first-token-latency-and-task-performance}

\textbf{WriteAlign offers multiple speed--accuracy trade-offs.} Four WriteAlign configurations lie on the measured speed--accuracy frontier with Qwen2.5-7B-Instruct (Figure~\ref{fig:cost}). Relative to Full Context, WriteAlign-4B reduces mean end-to-end TTFT by 15\% while achieving a higher macro score. WriteAlign-2B offers a $2.13\times$ speedup at a cost of 0.49 macro points. The two smaller configurations on the frontier further reduce latency at the expense of downstream accuracy.

\textbf{Longer inputs yield greater efficiency gains.} On shorter inputs, compression can take more time than it saves in reader inference. WriteAlign-4B slightly increases mean TTFT on 4K--8K inputs but reduces it by 21.6\% on 16K--32K inputs relative to Full Context (Table~\ref{tab:cost_bins}). WriteAlign-2B reduces mean TTFT across all three length ranges.

\textbf{WriteAlign reduces compression overhead.} On the same Qwen2.5-0.5B-Instruct backbone, WriteAlign uses less compression time and peak GPU memory than Sentinel in every length bin (Figure~\ref{fig:compressor_cost_by_length}). On 16K--32K inputs, it reduces mean compression latency by 15.3\% and P95 peak GPU memory by 68.5\%. WriteAlign retains attention weights only at the final prediction position, so storage for these weights scales linearly rather than quadratically with input length (Appendix~\ref{app:inference}).







\section{Understanding WriteAlign}
\label{analysis}
\label{sec:analysis}

We investigate what prediction alignment adds to write magnitude, how reliably the model's own prediction guides evidence selection, and why WriteAlign aggregates absolute projections at the head level. For evidence selection, we evaluate Qwen2.5-0.5B-Instruct, Qwen3.5-4B, and Llama-3.1-8B-Instruct on the same 1,000 2WikiMQA validation questions with a 100-token budget. Evidence F1 is the sentence-level F1 between selected and annotated supporting sentences, averaged over questions (Appendix~\ref{app:shuffle_defs}).

\subsection{Prediction Alignment Beyond Write Magnitude}
\label{prediction-alignment-beyond-write-magnitude}
\label{sec:alignment_beyond_magnitude}

\textbf{Prediction alignment distinguishes evidence among sentences with strong writes.} Within each question, we group sentences into quintiles independently by total write magnitude and prediction alignment. We compute sentence-level alignment as the magnitude-weighted mean of absolute cosines across heads and layers (Equation~\eqref{eq:decomposition}). For all three compressors, the gap in evidence density between the lowest and highest alignment quintiles is largest among sentences with the strongest writes (Figure~\ref{fig:evidence_quintiles}). In this group, the share of supporting sentences rises from 18.33\% to 49.63\% for Llama-3.1-8B.

\textbf{Both magnitude and alignment contribute to evidence selection.} WriteAlign achieves the highest Evidence F1 for all three compressors (Table~\ref{tab:projection_control}). Using cosine similarity alone substantially lowers performance. Adding prediction alignment to write magnitude improves Evidence F1 by up to 2.53 points, with statistically significant gains for the 0.5B and 8B models (Table~\ref{tab:answer_gains}). To test whether the correspondence between sentences and predictions matters, we shuffle prediction directions across questions or shuffle alignment among similar-length sentences within each question. Both interventions reduce Evidence F1 for every compressor, even though the latter preserves write magnitudes and per-head score totals (Appendix~\ref{app:factor_shuffling}).

\begin{table}[!ht]
\centering
\captionsetup{skip=3pt}
\footnotesize
\renewcommand{\arraystretch}{.94}
\setlength{\tabcolsep}{2pt}
\begin{tabular*}{\linewidth}{@{\extracolsep{\fill}}lrrr@{}}
\toprule
Scoring rule & \shortstack[r]{Qwen2.5\\0.5B} & \shortstack[r]{Qwen3.5\\4B} & \shortstack[r]{Llama-3.1\\8B}\\
\midrule
Attention weights & 27.99 & 44.01 & 41.95\\
Write magnitude & 28.82 & 43.55 & 46.08\\
Cosine only & 22.10 & 30.07 & 29.17\\
Shuffled prediction & 28.24 & 42.70 & 45.40\\
One weight per head & 29.93 & 43.53 & 47.35\\
WriteAlign & \textbf{31.35} & \textbf{44.21} & \textbf{47.82}\\
\bottomrule
\end{tabular*}
\caption{Evidence F1 on 1,000 2WikiMQA questions at a 100-token budget.}
\label{tab:projection_control}
\end{table}

\textbf{Downstream performance.} On LongBench at 1,500 tokens with DeepSeek as the reader, WriteAlign scores higher than attention weights on all three backbones (Table~\ref{tab:alignment_longbench}). The gains are statistically significant for the 4B and 8B compressors. Differences from write magnitude vary in sign and are statistically inconclusive for all three compressors.

\begin{figure*}[!t]
\centering
\captionsetup{skip=3pt}
\begingroup
\setlength{\unitlength}{1pt}
\fontfamily{phv}\mdseries\fontsize{8.1}{9}\selectfont
\definecolor{waInk}{HTML}{20343E}
\color{waInk}
\newcommand{\waLabel}[3]{\put(#1,#2){\makebox(0,0){#3}}}
\newcommand{\waCell}[5]{%
  \put(#1,#2){\color[HTML]{#3}\rule{24.8pt}{11.6pt}}%
  \put(#1,#2){\makebox(24.8,11.6){\color{#4}#5}}}
\begin{picture}(453,97)
\waLabel{5}{51}{\rotatebox[origin=c]{90}{Write magnitude}}
\waLabel{223}{5}{Prediction alignment}
\waLabel{16}{75}{1}
\waLabel{16}{62.7}{2}
\waLabel{16}{50.4}{3}
\waLabel{16}{38.1}{4}
\waLabel{16}{25.8}{5}
\waLabel{85.4}{90}{{\fontsize{8.5}{9}\selectfont (a) Qwen2.5-0.5B}}
\waLabel{34.4}{15}{1}
\waLabel{59.9}{15}{2}
\waLabel{85.4}{15}{3}
\waLabel{110.9}{15}{4}
\waLabel{136.4}{15}{5}
\waCell{22}{69.2}{FCF1E7}{waInk}{1.01}
\waCell{47.5}{69.2}{FCEFE3}{waInk}{1.50}
\waCell{73}{69.2}{FCF1E6}{waInk}{1.11}
\waCell{98.5}{69.2}{FCF2E8}{waInk}{0.90}
\waCell{124}{69.2}{FCF0E4}{waInk}{1.42}
\waCell{22}{56.9}{FBEADA}{waInk}{2.63}
\waCell{47.5}{56.9}{FBE7D4}{waInk}{3.43}
\waCell{73}{56.9}{FBE8D5}{waInk}{3.22}
\waCell{98.5}{56.9}{FBE7D4}{waInk}{3.32}
\waCell{124}{56.9}{FBE0C7}{waInk}{4.94}
\waCell{22}{44.6}{FBE4CF}{waInk}{4.04}
\waCell{47.5}{44.6}{FBE5D1}{waInk}{3.79}
\waCell{73}{44.6}{FBE3CD}{waInk}{4.23}
\waCell{98.5}{44.6}{FBDDC3}{waInk}{5.49}
\waCell{124}{44.6}{FBD5B5}{waInk}{7.25}
\waCell{22}{32.3}{FBDBBE}{waInk}{6.07}
\waCell{47.5}{32.3}{FBD9BC}{waInk}{6.38}
\waCell{73}{32.3}{FBDDC2}{waInk}{5.62}
\waCell{98.5}{32.3}{FAD4B3}{waInk}{7.51}
\waCell{124}{32.3}{F9B388}{waInk}{14.85}
\waCell{22}{20}{FACAA1}{waInk}{9.79}
\waCell{47.5}{20}{F9BF95}{waInk}{12.13}
\waCell{73}{20}{F9BE93}{waInk}{12.45}
\waCell{98.5}{20}{F8B085}{waInk}{15.48}
\waCell{124}{20}{C7544D}{white}{34.42}
\input{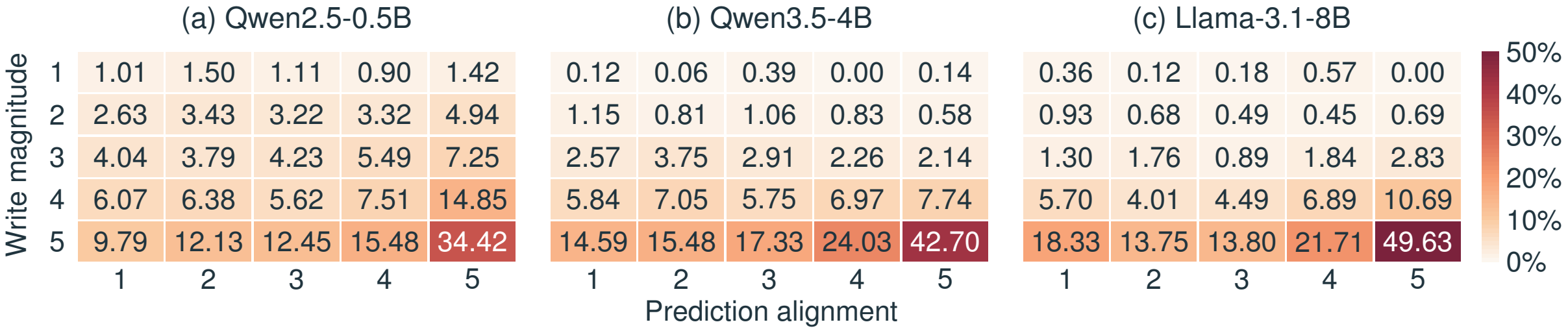}
\waLabel{359.4}{90}{{\fontsize{8.5}{9}\selectfont (c) Llama-3.1-8B}}
\waLabel{308.4}{15}{1}
\waLabel{333.9}{15}{2}
\waLabel{359.4}{15}{3}
\waLabel{384.9}{15}{4}
\waLabel{410.4}{15}{5}
\waCell{296}{69.2}{FCF4EC}{waInk}{0.36}
\waCell{321.5}{69.2}{FCF5EE}{waInk}{0.12}
\waCell{347}{69.2}{FCF5EE}{waInk}{0.18}
\waCell{372.5}{69.2}{FCF3EA}{waInk}{0.57}
\waCell{398}{69.2}{FCF6EF}{waInk}{0.00}
\waCell{296}{56.9}{FCF2E8}{waInk}{0.93}
\waCell{321.5}{56.9}{FCF3EA}{waInk}{0.68}
\waCell{347}{56.9}{FCF4EB}{waInk}{0.49}
\waCell{372.5}{56.9}{FCF4EB}{waInk}{0.45}
\waCell{398}{56.9}{FCF3E9}{waInk}{0.69}
\waCell{296}{44.6}{FCF0E5}{waInk}{1.30}
\waCell{321.5}{44.6}{FCEEE1}{waInk}{1.76}
\waCell{347}{44.6}{FCF2E8}{waInk}{0.89}
\waCell{372.5}{44.6}{FCEEE0}{waInk}{1.84}
\waCell{398}{44.6}{FBE9D8}{waInk}{2.83}
\waCell{296}{32.3}{FBDCC1}{waInk}{5.70}
\waCell{321.5}{32.3}{FBE4CF}{waInk}{4.01}
\waCell{347}{32.3}{FBE2CB}{waInk}{4.49}
\waCell{372.5}{32.3}{FBD7B8}{waInk}{6.89}
\waCell{398}{32.3}{FAC69C}{waInk}{10.69}
\waCell{296}{20}{F8A478}{waInk}{18.33}
\waCell{321.5}{20}{F9B88D}{waInk}{13.75}
\waCell{347}{20}{F9B88D}{waInk}{13.80}
\waCell{372.5}{20}{F2936B}{waInk}{21.71}
\waCell{398}{20}{7B223C}{white}{49.63}
\newcommand{\waBand}[3]{%
  \begingroup
  \definecolor{waStart}{HTML}{#2}\definecolor{waEnd}{HTML}{#3}%
  \count255=0 \dimen0=#1pt
  \loop
    \put(429,0){\raisebox{\dimen0}[0pt][0pt]{\color{waEnd!\the\count255!waStart}\rule{5pt}{1.32pt}}}%
    \advance\dimen0 by 1.216pt \advance\count255 by 10
  \ifnum\count255<100\repeat
  \endgroup}
\waBand{20}{FCF6EF}{FAC99F}
\waBand{32.16}{FAC99F}{F79C70}
\waBand{44.32}{F79C70}{DA6953}
\waBand{56.48}{DA6953}{AF3945}
\waBand{68.64}{AF3945}{79213C}
\put(436,20){\makebox(0,0)[l]{0\%}}
\put(436,32.16){\makebox(0,0)[l]{10\%}}
\put(436,44.32){\makebox(0,0)[l]{20\%}}
\put(436,56.48){\makebox(0,0)[l]{30\%}}
\put(436,68.64){\makebox(0,0)[l]{40\%}}
\put(436,80.8){\makebox(0,0)[l]{50\%}}
\end{picture}
\endgroup
\caption{Percentage of supporting sentences in each 2WikiMQA bin. Quintiles run from 1 (lowest) to 5 (highest).}
\label{fig:evidence_quintiles}
\end{figure*}

\begin{table}[!ht]
\centering
\captionsetup{skip=3pt}
\fontsize{8}{8.8}\selectfont
\renewcommand{\arraystretch}{.94}
\setlength{\tabcolsep}{1pt}
\begin{tabular*}{\linewidth}{@{\extracolsep{\fill}}lrrr@{}}
\toprule
Scoring rule & \shortstack[r]{Qwen2.5\\0.5B} & \shortstack[r]{Qwen3.5\\4B} & \shortstack[r]{Llama-3.1\\8B}\\
\midrule
Attention & 39.92 & 43.04 & 42.51\\
Magnitude & \textbf{40.80} & 43.51 & 42.95\\
WriteAlign & 40.51 & \textbf{43.71} & \textbf{43.37}\\
\midrule
$\Delta$ vs.\ Magn. & $-0.29$ & $+0.20$ & $+0.42$\\
95\% CI & $[-0.85,0.28]$ & $[-0.36,0.76]$ & $[-0.14,0.99]$\\
$\Delta$ vs.\ Attn. & $+0.59$ & $+0.67$ & $+0.86$\\
95\% CI & $[-0.05,1.25]$ & $[0.11,1.23]$ & $[0.18,1.57]$\\
\bottomrule
\end{tabular*}
\caption{LongBench macro scores with DeepSeek-V4.1-Flash-1214 at 1,500 tokens. $\Delta$ is WriteAlign minus the indicated rule. Table~\ref{tab:alignment_tasks} reports per-task scores.}
\label{tab:alignment_longbench}
\end{table}

\subsection{Reliability of Prediction-Guided Scoring}
\label{sec:scoring_reliability}

\textbf{Direct projection closely approximates gradient-based sentence rankings.}
To assess the approximation in Equation~\eqref{eq:direct-projection}, we replace $\mathbf d_{y^*}$ in Equation~\eqref{eq:rwu} with the exact local gradient $\mathbf g_\ell=\nabla_{\mathbf r_\ell}\log p_{y^*}$ at each layer. For each question, we compare rankings of individual absolute projections and of aggregated sentence scores using Spearman's $\rho$. Agreement increases after aggregation for every compressor (Table~\ref{tab:gradient_agreement}). Across all three models, sentence-level correlations exceed 0.94 and the top ten sentences overlap by at least 87\%.

\begin{table}[!ht]
\centering
\captionsetup{skip=3pt}
\footnotesize
\setlength{\tabcolsep}{2pt}
\begin{tabular*}{\linewidth}{@{\extracolsep{\fill}}lrrr@{}}
\toprule
Metric & \shortstack[r]{Qwen2.5\\0.5B} & \shortstack[r]{Qwen3.5\\4B} & \shortstack[r]{Llama-3.1\\8B}\\
\midrule
Head-level projection $\rho$ & 0.855 & 0.787 & 0.683\\
Sentence score $\rho$ & \textbf{0.941} & \textbf{0.951} & \textbf{0.946}\\
Top-5 overlap & 83.7\% & 85.8\% & 82.8\%\\
Top-10 overlap & 87.0\% & 88.9\% & 87.2\%\\
\bottomrule
\end{tabular*}
\caption{Direct projection vs.\ exact local gradients, averaged over 1,000 2WikiMQA questions.}
\label{tab:gradient_agreement}
\end{table}

\textbf{Prediction alignment changes which sentences are selected.} Compared with ranking by write magnitude, WriteAlign changes the selected sentence set on roughly half of the questions for each compressor (Table~\ref{tab:selection_changes}). Under the same budget, these changes yield net gains of 82, 30, and 62 supporting sentences across the 1,000 questions for Qwen2.5-0.5B, Qwen3.5-4B, and Llama-3.1-8B, respectively.

\textbf{Does alignment help when the compressor answers incorrectly?} LLMs can internally encode correct answers even when they generate incorrect responses \citep{orgad2025llms}. We group questions by whether the compressor answers correctly given the full context (Appendix~\ref{app:answer_correctness}). For both Qwen models, gains over write magnitude are larger on correctly answered questions. For Llama-3.1-8B, the observed gains are similar across groups. Even on the 417 questions it answers incorrectly, WriteAlign gains 1.82 Evidence F1 points over write magnitude and 1.75 over shuffled prediction (Table~\ref{tab:answer_gains}). Qwen2.5-0.5B also gains over both controls on incorrectly answered questions, while the results for Qwen3.5-4B are inconclusive.

\subsection{Absolute Projection and Head-wise Aggregation}
\label{evidence-on-the-leading-prediction-axis}
\label{evidence-lost-to-cross-head-cancellation}

\textbf{Negative projections capture complementary evidence.} By Equation~\eqref{eq:competing}, a negative projection onto the leading prediction direction implies a positive probability-weighted sum of projections onto alternative directions. We test whether this relationship extends to evidence selection. For each candidate token, we sum signed projections across heads and layers, then rank sentences separately by the magnitudes of positive and negative scores, allowing 100 tokens per ranking. Of the supporting sentences selected by the second candidate's positive scores, the leading candidate's negative scores recover 79.15--87.65\% across compressors, compared with only 4.1--13.5\% for its positive scores (Table~\ref{tab:overlap_neg}). This overlap may partly reflect the geometry of the prediction directions, which are opposed in the binary case (Appendix~\ref{app:binary}).

\begin{table}[!ht]
\centering
\footnotesize
\setlength{\tabcolsep}{2pt}
\begin{tabular*}{\linewidth}{@{\extracolsep{\fill}}lrrr@{}}
\toprule
Candidate & Qwen-0.5B & Qwen-4B & Llama-8B\\
\midrule
Top-2 & \textbf{83.42} (13.00) & \textbf{79.15} (13.66) & \textbf{87.65} (13.88)\\
Top-3 & 51.49 (13.58) & 43.27 (13.26) & 52.77 (13.97)\\
Top-4 & 49.32 (13.59) & 50.93 (13.98) & 54.37 (14.07)\\
Top-5 & 47.38 (12.83) & 51.27 (13.68) & 47.07 (14.44)\\
\bottomrule
\end{tabular*}
\caption{Percentage of each candidate's positive evidence recovered by Top-1 negative projections. Parentheses give chance overlap from 200 random rankings per question.}
\label{tab:overlap_neg}
\end{table}

\textbf{Combining both signs improves evidence selection.} With head-wise scoring and a fixed 100-token budget, negative projections alone outperform positive projections alone for every compressor (Table~\ref{tab:fixed_budget_controls}). Combining both signs yields the highest Evidence F1 across all three compressors.

\begin{table}[!ht]
\centering
\footnotesize
\setlength{\tabcolsep}{2pt}
\begin{tabular*}{\linewidth}{@{\extracolsep{\fill}}lrrrrrr@{}}
\toprule
& \multicolumn{2}{c}{Qwen-0.5B} & \multicolumn{2}{c}{Qwen-4B} & \multicolumn{2}{c}{Llama-8B}\\
\cmidrule(lr){2-3}\cmidrule(lr){4-5}\cmidrule(l){6-7}
Signs & Sum & Head & Sum & Head & Sum & Head\\
\midrule
Positive & 21.59 & 29.15 & 31.65 & 41.73 & 27.76 & 43.97\\
Negative & 20.83 & 30.49 & 23.02 & 43.77 & 28.56 & 47.65\\
Both & 30.30 & \textbf{31.35} & 41.75 & \textbf{44.21} & 45.48 & \textbf{47.82}\\
\bottomrule
\end{tabular*}
\caption{Evidence F1 at 100 tokens. We apply each scoring rule after summing projections (Sum) or separately to each head before summing (Head).}
\label{tab:fixed_budget_controls}
\end{table}

\begin{samepage}\textbf{Head-wise aggregation prevents cancellation.} \citet{kramár2024atpefficientscalablemethod} show that opposing contributions from the same model component can cancel across examples. We observe a related phenomenon within individual sentences, where different heads and layers produce opposing projections. Taking absolute values before summing improves Evidence F1 for all three compressors (Table~\ref{tab:fixed_budget_controls}). On supporting sentences recovered by head-wise scoring, summing first cancels 83.6--87.9\% of the total projection magnitude on average (Appendix~\ref{app:shuffle_defs}). Preserving individual contributions helps retain evidence that would otherwise receive low aggregate scores.\par\end{samepage}

\section{Related Work}
\label{related-work}

\textbf{Context compression.} Existing context compression methods estimate the importance of contextual information through token predictability or learned relevance. Selective Context removes low-information tokens \citep{li-etal-2023-compressing}, while LLMLingua and LongLLMLingua perform budget-aware token pruning, with the latter incorporating query information \citep{jiang-etal-2023-llmlingua,jiang-etal-2024-longllmlingua}. Other approaches learn retention decisions through knowledge distillation or self-supervision \citep{pan-etal-2024-llmlingua,chung-etal-2024-selection}. RECOMP trains extractive and abstractive compressors for retrieval-augmented generation \citep{xu2024recomp}, and CPC learns question--sentence relevance through contrastive training \citep{liskavets2025cpc}. In contrast, WriteAlign estimates sentence importance directly from the internal computation and emerging predictions of a frozen LLM, without compression-specific training or calibration data.

\textbf{Attention-based context selection.} Attention provides an accessible signal for identifying relevant contextual information and has been exploited for context filtering \citep{wang2025quito,fang2025attentionrag}, document reranking \citep{chen2025icr}, and context compression at different granularities \citep{choi-etal-2024-reading,zhao2025attncomp,luo-etal-2025-attncomp}. Prior work investigates which attention heads or layers provide informative selection signals \citep{jin-etal-2024-cutting,shi-etal-2026-discovering}. EHPC identifies evaluator heads through synthetic retrieval tasks \citep{fei2025ehpc}, DAC incorporates entropy into attention-based token scoring \citep{zhao-etal-2025-dac}, and Sentinel learns to aggregate head-wise sentence attention through supervised probing \citep{zhang2025sentinel}. These approaches primarily exploit attention weights or patterns, leaving the vector contributions produced by attention and their relationship to model predictions underexplored in context compression. WriteAlign moves beyond attention weights by directly measuring the alignment between sentence-level attention writes and the model's own prediction direction.

\textbf{Prediction attribution.} \citet{kobayashi-etal-2020-attention} show that transformed value vectors provide information beyond attention weights. ALTI traces contextual mixing across layers \citep{ferrando-etal-2022-measuring}, while ALTI-Logit and DecompX attribute model predictions to contextual contributions \citep{ferrando-etal-2023-explaining,modarressi-etal-2023-decompx}. \mbox{LOCOS} projects attention writes onto the output vector of a known answer token to score individual heads and also derives a log-probability-based attribution direction \citep{gema2026locos}. WriteAlign instead derives its prediction direction from the model's own next-token distribution, allowing sentence importance to be estimated before the answer is available. It aggregates absolute write projections across heads and layers to select informative sentences without annotated evidence, calibration data, or additional decoding.

\section{Conclusion}
\label{conclusion}

We show that prediction alignment provides information about sentence relevance beyond attention weights and write magnitude. Even among sentences with similarly strong attention writes, those more aligned with the model's prediction are more likely to contain supporting evidence. We further find that projections of both signs capture supporting evidence and that summing signed projections across heads can obscure this information. These findings motivate WriteAlign, a training-free context compressor that aggregates absolute write projections in a single prefill pass per context window. Across twelve LongBench tasks, WriteAlign achieves competitive performance with supervised compressors and offers multiple trade-offs between inference efficiency and downstream accuracy.

\par\endgroup
\clearpage

\hypertarget{limitations}{%
\section*{Limitations}\label{limitations}}
\addcontentsline{toc}{section}{Limitations}

WriteAlign directly projects intermediate attention writes onto the prediction direction at the LM-head input. This approximation does not explicitly account for subsequent transformations of the residual stream. On 2WikiMQA, the resulting sentence rankings closely agree with those obtained using exact local gradients (Spearman's $\rho$ of 0.941--0.951 across three compressors, Table~\ref{tab:gradient_agreement}). Future work could investigate layer-specific approximations that account for these transformations while preserving the computational efficiency of a single prefill.

WriteAlign derives its prediction direction from the next-token distribution at a single prediction position per context window. As information needs may evolve throughout generation, a single prediction direction may overlook evidence relevant to later generation steps. Exploring multiple prediction positions could help capture such evidence at additional computational cost.

We evaluate inference efficiency on a single NVIDIA RTX 5090 using Hugging Face Transformers and PyTorch SDPA. The measured speedups depend on input length and the relative computational costs of compression and reader inference. Their generalizability to other hardware, optimized inference engines, and continuous batching remains to be evaluated.

\hypertarget{ai-assistance-statement}{%
\section*{AI Assistance Statement}\label{ai-assistance-statement}}
\addcontentsline{toc}{section}{AI Assistance Statement}

Generative AI tools, including ChatGPT and Gemini, were used to assist with research discussions and language editing. The authors take full responsibility for the final manuscript.

\begingroup
\hypersetup{urlcolor=black}
\bibliography{references}
\endgroup
\appendix
\section{Method and Implementation Details}
\label{method-details}

\subsection{Binary-Case Equivalence}
\label{app:binary}
\label{app:derivations}

Consider a softmax restricted to two tokens $a$ and $b$, where $a=y^*$. Since $p_a+p_b=1$, their prediction directions satisfy

\begin{equation}
\begin{aligned}
\mathbf{d}_a &= p_b(\mathbf{w}_a-\mathbf{w}_b),\\
\mathbf{d}_b &= -p_a(\mathbf{w}_a-\mathbf{w}_b)
\end{aligned}
\label{eq:binary_scores}
\end{equation}

For an individual attention write $\mathbf{m}$, let $x_a=\mathbf{d}_a^\top\mathbf{m}$ and $x_b=\mathbf{d}_b^\top\mathbf{m}$. Since $p_bx_b=-p_ax_a$, we obtain

\begin{equation}
p_a[x_a]_+ + p_b[x_b]_+ = p_a|x_a|
\end{equation}

where $[x]_+=\max(x,0)$. Summing over heads and layers gives $p_a S_i$, where $S_i$ is the WriteAlign score in Equation~\eqref{eq:rwu}. The two scores therefore induce identical sentence rankings within the same window.

This equivalence does not generally extend to the full vocabulary, where different alternative prediction directions need not be collinear and their projections may cancel in the weighted aggregation.

\subsection{Compression Algorithm}
\label{sentence-selection-algorithm}
\label{app:algorithm}

Algorithm~\ref{alg:rwu} scores each sentence-aligned window independently. We pool the raw scores across windows and rank all sentences under one document budget, breaking ties by source position. The evaluation protocol specifies the token count $\tau$. On LongBench, the count includes separators.

Appendix~\ref{app:window_sensitivity} examines the effect of compressor window size.

\begin{algorithm}[H]
\caption{WriteAlign: Prediction-Guided Context Compression}
\label{alg:rwu}
\begin{algorithmic}[1]
\Require Context $D$, query or instruction $q$, frozen compressor $f_\theta$, token budget $B$, tokenizer count $\tau$
\Ensure Compressed context within budget $B$
\If{$\tau(D)\leq B$}
    \State \Return $D$
\EndIf
\State Split $D$ into sentences $s_1,\ldots,s_N$
\For{each sentence-aligned window $W$ of $D$}
    \State Perform a single prefill of $f_\theta(W,q)$
    \State Extract writes and next-token probabilities at the final prompt position $t$
    \State Identify $y^*=\arg\max_{v\in\mathcal{V}}p_v$
    \State Compute $\mathbf{d}_{y^*}$ using Equation~\eqref{eq:direction}
    \For{each sentence $s_i$ in $W$}
        \State Compute $S_i$ using Equation~\eqref{eq:rwu}
    \EndFor
\EndFor
\State $C\gets\varnothing$
\For{$s_i$ in descending order of $S_i$}
    \If{$\tau(\mathrm{serialize}(C\cup\{s_i\}))\leq B$}
        \State $C\gets C\cup\{s_i\}$
    \EndIf
\EndFor
\State \Return $\mathrm{serialize}(C)$ in source order
\end{algorithmic}
\end{algorithm}

\subsection{Implementation Details}
\label{inference-implementation}
\label{app:inference}

\textbf{Compressor prompt.} For QA, we preserve document order and list each sentence on a separate line under its document title.

\begingroup
\fontsize{8.5}{10}\selectfont
\begin{verbatim}
Document 1: {title}
{sentence}

Document 2: {title}
{sentence}

Answer with only the shortest answer span.
Question: {question}
Answer:
\end{verbatim}
\endgroup

We apply the native chat template to one user message with \texttt{add\_generation\_prompt=True}. The resulting prompt includes the assistant prefix. We extract the attention row $A_{t,:}^{\ell,h}$ and logits at position $t$, the last token of the fully formatted prompt. These logits predict the first response token. We do not decode any tokens.

\textbf{Attention write extraction.} We use PyTorch scaled dot-product attention (SDPA) with KV caching disabled during prefill. Per full-attention layer, we retain only row $t$ for each query head ($H$ heads, $T$ tokens, $HT$ weights). In grouped-query attention, $\mathbf{V}_j^{\ell,h}$ in Equation~\eqref{eq:write} comes from the key--value head $g(h)$ associated with query head $h$. We aggregate attention-weighted values by sentence and apply the output projections in FP32 on the GPU, then release the captured weights and values.

\textbf{Architecture-specific implementation.} We extract writes from all attention layers in Qwen2.5 (0.5B, 1.5B, 3B), Llama-3.2 (1B, 3B), and Llama-3.1 (8B). For Qwen3.5, we use only the full-attention layers (6, 6, and 8 for 0.8B, 2B, and 4B, respectively). We apply each head's native output gate $\mathbf{g}_t^{\ell,h}$ elementwise before the output projection:
\begin{equation}
\label{eq:gated}
\mathbf{m}_i^{\ell,h}
=W_O^{\ell,h}\left(
\mathbf{g}_t^{\ell,h}\odot
\sum_{j\in I_i} A_{tj}^{\ell,h}\mathbf{V}_j^{\ell,h}
\right)
\end{equation}
Gated DeltaNet layers use FlashQLA for chunked updates and causal-conv1d for causal convolution. The timed implementation uses Transformers 5.20.2, FlashQLA 0.1.4, TileLang 0.1.16, and causal-conv1d 1.7.0.

\hypertarget{longbench-evaluation-and-results}{%
\section{LongBench Evaluation and Results}\label{longbench-evaluation-and-results}}

\label{app:longbench}

\hypertarget{evaluation-protocol}{%
\subsection{Evaluation Protocol}\label{evaluation-protocol}}

\label{app:protocol}

\textbf{Reader prompts and decoding.} We use the official task-specific LongBench prompts \citep{bai-etal-2024-longbench}. Each reader uses the system prompt \emph{You are a helpful assistant.} We set the temperature to zero for all readers and disable thinking for Qwen3.5-9B and DeepSeek. We access DeepSeek through the \texttt{deepseek-flash} endpoint.

\textbf{Document budgets.} Full Context uses the original document without compression. For both Qwen readers, we truncate the document only as needed to fit the 32,768-token window after reserving space for the prompt and output. For compressed inputs, we replace the document with the selected text. We measure document budgets with the Qwen2.5-7B-Instruct tokenizer for all readers.

\textbf{Compressor windows.} Sentinel and WriteAlign split documents at sentence boundaries after reserving space for the query or instruction, prompt template, and special tokens. The input windows are 32,768 tokens for Qwen2.5-0.5B-Instruct, 131,072 for Llama-3.1-8B-Instruct, and 262,144 for Qwen3.5 compressors. Both methods use the same query or instruction for each window and share one budget across windows.

\hypertarget{compressor-configurations-and-comparison}{%
\subsection{Compressor Configurations}
\label{compressor-configurations-and-comparison}}
\label{app:compressor_comparison}

In Table~\ref{tab:compressor_comparison}, training includes compression-specific training of released checkpoints. Calibration uses additional examples for head selection or probe fitting. We report native input windows for WriteAlign and attention-based baselines and configured windows for the remaining methods.

\begin{table*}[!tp]
\renewcommand{\arraystretch}{1.16}
\centering
\small
\setlength{\tabcolsep}{3pt}
\begin{tabular*}{\textwidth}{@{\extracolsep{\fill}}lllrll@{}}
\toprule
Method & Backbone & Unit & Window & Training & Calibration\\
\midrule
LongLLMLingua & Llama-2-7b-hf & Token & 4K & None & None\\
\midrule
EHPC & Llama-3.1-8B-Instruct & Token & 128K & None & Synthetic QA\\
\midrule
LLMLingua-2 & XLM-RoBERTa-Large & Token & 512 & Token classifier & None\\
CPC & Mistral-7B-Instruct-v0.2 & Sentence & 6K & Contrastive & None\\
Sentinel-0.5B & Qwen2.5-0.5B-Instruct & Sentence & 32K & Linear probe & QA labels\\
Sentinel-8B & Llama-3.1-8B-Instruct & Sentence & 128K & Linear probe & QA labels\\
\midrule
WriteAlign-0.5B & Qwen2.5-0.5B-Instruct & Sentence & 32K & None & None\\
WriteAlign-4B & Qwen3.5-4B & Sentence & 256K & None & None\\
WriteAlign-8B & Llama-3.1-8B-Instruct & Sentence & 128K & None & None\\
\bottomrule
\end{tabular*}
\caption{Compressor configurations. Windows use each model's tokenizer (1K = 1,024 tokens).}
\label{tab:compressor_comparison}
\end{table*}

\textbf{Attention-based baselines.} Sentinel applies supervised linear probes to Qwen2.5-0.5B-Instruct or Llama-3.1-8B-Instruct. EHPC uses the released configuration for Llama-3.1-8B-Instruct, with eight evaluator heads at layer index 13 (zero-based), a 16-token observation window, and average pooling with a kernel size of 32.

\textbf{Other baselines.} We run LongLLMLingua with Llama-2-7b-hf in bfloat16 using the \texttt{PromptCompressor} class from Microsoft's official LLMLingua repository. LLMLingua-2 uses the released XLM-RoBERTa-Large classifier trained on MeetingBank. CPC uses Mistral-7B-Instruct-v0.2 with the released CPC LoRA adapter and scores sentences by cosine similarity.

\hypertarget{task-level-results}{%
\subsection{Task-Level Results}\label{task-level-results}}

\label{app:budget}

We evaluate 150 examples from MultiFieldQA-en and 200 from each other task. All 2,350 examples count toward the scores, including those with empty predictions. Macro weights all twelve tasks equally. Language and task-group averages give equal weight to each constituent task.

In Table~\ref{tab:main}, English single-document QA covers NarrativeQA, Qasper, and MultiFieldQA-en. Multi-document QA covers HotpotQA, 2WikiMQA, and MuSiQue. Summarization covers GovReport, QMSum, and MultiNews. The corresponding Chinese tasks are MultiFieldQA-zh, DuReader, and VCSUM.

\ReserveText{7\baselineskip}
In Tables~\ref{tab:qwen_tasks}--\ref{tab:qwen_tasks_1000}, Full denotes uncompressed context. At 1,500 tokens, Raw denotes Raw Attention on Qwen2.5-0.5B-Instruct using the Sentinel extractor without its classifier. S-0.5 and S-8 denote the two Sentinel proxies. Long and L2 denote LongLLMLingua and LLMLingua-2, respectively.

\begin{table*}[!tp]\centering\footnotesize\setlength{\tabcolsep}{2.4pt}
\renewcommand{\arraystretch}{.96}
\begin{tabular*}{\textwidth}{@{\extracolsep{\fill}}l*{11}{r}@{}}\toprule
\multicolumn{9}{l}{} & \multicolumn{3}{c}{WriteAlign}\\
Task & Full & Raw & Long & L2 & CPC & EHPC & S-0.5 & S-8 & 0.5B & 4B & 8B\\\midrule
HotpotQA & 59.30 & 49.78 & 55.05 & 35.49 & 50.17 & 59.01 & 55.13 & 59.23 & 55.30 & 59.78 & 58.23\\
2WikiMQA & 47.31 & 43.17 & 43.57 & 29.51 & 45.47 & 48.71 & 45.39 & 48.97 & 45.49 & 50.07 & 45.47\\
MuSiQue & 31.29 & 29.26 & 27.87 & 18.92 & 31.49 & 36.14 & 34.71 & 37.75 & 32.03 & 38.42 & 38.38\\
NarrativeQA & 29.67 & 21.43 & 16.22 & 12.09 & 20.78 & 22.49 & 19.93 & 30.25 & 22.70 & 26.30 & 27.89\\
Qasper & 44.16 & 44.51 & 32.42 & 36.56 & 41.80 & 46.71 & 44.16 & 45.25 & 43.91 & 42.63 & 43.86\\
MultiFieldQA-en & 52.12 & 52.15 & 46.90 & 36.44 & 53.62 & 51.86 & 52.89 & 51.78 & 53.76 & 51.24 & 52.87\\
GovReport & 32.69 & 31.05 & 28.75 & 28.02 & 28.82 & 30.57 & 31.72 & 33.68 & 31.43 & 34.20 & 33.64\\
QMSum & 23.58 & 20.02 & 23.04 & 21.51 & 22.03 & 22.45 & 21.94 & 24.26 & 20.51 & 23.11 & 22.97\\
MultiNews & 24.24 & 24.18 & 24.06 & 25.12 & 23.40 & 23.80 & 24.35 & 25.65 & 23.95 & 25.86 & 25.76\\
\midrule
MultiFieldQA-zh & 61.80 & 59.69 & 40.90 & 41.94 & 55.65 & 61.32 & 61.66 & 62.25 & 61.41 & 62.47 & 63.13\\
DuReader & 17.51 & 19.03 & 17.35 & 17.21 & 15.17 & 16.04 & 17.53 & 17.94 & 17.90 & 18.10 & 19.34\\
VCSUM & 15.69 & 11.29 & 11.90 & 14.30 & 12.34 & 12.97 & 10.42 & 14.66 & 11.13 & 14.57 & 14.30\\
\midrule
Macro & 36.61 & 33.80 & 30.67 & 26.43 & 33.40 & 36.01 & 34.99 & 37.64 & 34.96 & 37.23 & 37.15\\
\bottomrule\end{tabular*}
\caption{Twelve-task LongBench scores with Qwen2.5-7B-Instruct at a 1,500-token document budget.}\label{tab:qwen_tasks}
\end{table*}

\begin{table*}[!tp]\centering\footnotesize\setlength{\tabcolsep}{2.4pt}
\renewcommand{\arraystretch}{.96}
\begin{tabular*}{\textwidth}{@{\extracolsep{\fill}}l*{11}{r}@{}}\toprule
\multicolumn{9}{l}{} & \multicolumn{3}{c}{WriteAlign}\\
Task & Full & Raw & Long & L2 & CPC & EHPC & S-0.5 & S-8 & 0.5B & 4B & 8B\\\midrule
HotpotQA & 71.23 & 63.81 & 63.50 & 52.22 & 62.48 & 72.66 & 64.73 & 68.03 & 62.95 & 69.79 & 71.05\\
2WikiMQA & 71.28 & 59.64 & 59.32 & 50.17 & 64.47 & 70.82 & 63.46 & 72.51 & 62.09 & 71.96 & 70.83\\
MuSiQue & 52.84 & 42.92 & 33.37 & 27.68 & 44.49 & 53.08 & 45.32 & 52.19 & 45.18 & 55.57 & 52.50\\
NarrativeQA & 38.14 & 28.52 & 23.66 & 19.62 & 27.68 & 31.92 & 28.56 & 35.05 & 28.93 & 34.49 & 34.78\\
Qasper & 48.56 & 48.22 & 36.67 & 41.15 & 45.31 & 49.10 & 48.13 & 49.21 & 48.39 & 49.87 & 49.38\\
MultiFieldQA-en & 59.41 & 57.46 & 51.68 & 36.71 & 57.37 & 56.81 & 57.33 & 56.17 & 57.20 & 59.63 & 58.69\\
GovReport & 32.10 & 33.72 & 28.15 & 27.23 & 30.45 & 33.92 & 34.09 & 34.58 & 34.13 & 34.97 & 33.46\\
QMSum & 23.12 & 19.67 & 21.82 & 20.01 & 22.48 & 22.61 & 21.84 & 23.25 & 19.65 & 21.74 & 21.68\\
MultiNews & 27.47 & 27.22 & 25.78 & 26.41 & 26.89 & 27.26 & 27.45 & 27.81 & 27.46 & 27.50 & 27.49\\
\midrule
MultiFieldQA-zh & 65.73 & 63.87 & 40.94 & 46.38 & 59.00 & 64.57 & 66.49 & 65.55 & 66.57 & 66.67 & 66.12\\
DuReader & 17.18 & 19.76 & 16.94 & 19.00 & 16.31 & 16.97 & 17.85 & 17.47 & 19.50 & 18.02 & 20.06\\
VCSUM & 13.90 & 14.28 & 11.18 & 13.94 & 14.43 & 14.09 & 13.97 & 14.36 & 14.09 & 14.32 & 14.41\\
\midrule
Macro & 43.41 & 39.92 & 34.42 & 31.71 & 39.28 & 42.82 & 40.77 & 43.02 & 40.51 & 43.71 & 43.37\\
\bottomrule\end{tabular*}
\caption{LongBench scores with DeepSeek-V4.1-Flash-1214 at a 1,500-token budget.}\label{tab:deepseek_tasks}
\end{table*}

\begin{table*}[!tp]\centering\fontsize{8.5}{10.2}\selectfont\setlength{\tabcolsep}{2.4pt}
\renewcommand{\arraystretch}{.94}
\begin{tabular*}{\textwidth}{@{\extracolsep{\fill}}l*{9}{r}@{}}\toprule
\multicolumn{7}{@{}l}{\textbf{500 tokens}} & \multicolumn{3}{c}{WriteAlign}\\
Task & Full & L2 & CPC & EHPC & S-0.5 & S-8 & 0.5B & 4B & 8B\\\midrule
HotpotQA & 61.65 & 30.20 & 48.57 & 31.92 & 50.69 & 62.33 & 51.04 & 61.43 & 62.57\\
2WikiMQA & 63.95 & 25.13 & 45.46 & 42.42 & 44.84 & 54.60 & 45.53 & 59.51 & 54.50\\
MuSiQue & 48.34 & 9.72 & 31.01 & 13.56 & 31.04 & 39.57 & 31.07 & 48.50 & 40.92\\
NarrativeQA & 30.30 & 12.89 & 19.73 & 21.41 & 14.44 & 19.86 & 22.15 & 28.61 & 26.98\\
Qasper & 50.03 & 28.34 & 39.72 & 44.10 & 46.05 & 45.67 & 44.06 & 46.33 & 44.86\\
MultiFieldQA-en & 56.53 & 25.95 & 52.72 & 41.20 & 53.51 & 56.19 & 53.32 & 57.20 & 58.13\\
GovReport & 31.21 & 22.95 & 24.49 & 26.29 & 29.08 & 28.88 & 27.76 & 29.86 & 27.93\\
QMSum & 21.99 & 14.77 & 20.17 & 16.43 & 18.14 & 20.97 & 16.64 & 18.77 & 19.02\\
MultiNews & 23.60 & 20.77 & 20.12 & 20.55 & 21.17 & 21.55 & 20.91 & 21.93 & 21.58\\
\midrule
MultiFieldQA-zh & 67.64 & 25.44 & 41.48 & 58.83 & 61.67 & 64.46 & 61.06 & 64.52 & 63.57\\
DuReader & 13.92 & 16.38 & 16.48 & 15.52 & 15.14 & 15.21 & 15.13 & 15.51 & 16.34\\
VCSUM & 12.96 & 11.12 & 13.16 & 12.24 & 12.03 & 13.35 & 12.23 & 12.24 & 12.68\\
\midrule
MH-3 & 57.98 & 21.68 & 41.68 & 29.30 & 42.19 & 52.17 & 42.55 & 56.48 & 52.66\\
QA-8 & 49.04 & 21.76 & 36.90 & 33.62 & 39.67 & 44.74 & 40.42 & 47.70 & 45.98\\
Summ-4 & 22.44 & 17.40 & 19.48 & 18.88 & 20.11 & 21.19 & 19.39 & 20.70 & 20.30\\
\textbf{Macro} & 40.18 & 20.31 & 31.09 & 28.71 & 33.15 & 36.89 & 33.41 & \textbf{38.70} & 37.42\\
\bottomrule\end{tabular*}\par\smallskip
\begin{tabular*}{\textwidth}{@{\extracolsep{\fill}}l*{9}{r}@{}}\toprule
\multicolumn{7}{@{}l}{\textbf{1,000 tokens}} & \multicolumn{3}{c}{WriteAlign}\\
Task & Full & L2 & CPC & EHPC & S-0.5 & S-8 & 0.5B & 4B & 8B\\\midrule
HotpotQA & 61.65 & 32.76 & 53.18 & 40.02 & 51.62 & 63.33 & 57.01 & 64.78 & 64.60\\
2WikiMQA & 63.95 & 31.66 & 50.33 & 50.21 & 53.92 & 61.82 & 54.11 & 61.20 & 59.12\\
MuSiQue & 48.34 & 11.85 & 33.32 & 17.05 & 34.87 & 42.76 & 34.93 & 46.53 & 48.18\\
NarrativeQA & 30.30 & 15.95 & 23.00 & 25.48 & 18.47 & 23.33 & 23.98 & 27.50 & 29.58\\
Qasper & 50.03 & 38.51 & 44.66 & 46.75 & 46.27 & 46.28 & 48.32 & 48.55 & 47.70\\
MultiFieldQA-en & 56.53 & 29.98 & 55.51 & 46.41 & 55.62 & 55.57 & 55.14 & 59.44 & 58.67\\
GovReport & 31.21 & 24.83 & 27.32 & 28.51 & 30.92 & 30.99 & 30.33 & 31.59 & 30.02\\
QMSum & 21.99 & 17.74 & 20.76 & 17.92 & 19.23 & 21.89 & 18.82 & 20.20 & 20.19\\
MultiNews & 23.60 & 22.21 & 22.02 & 22.44 & 22.93 & 23.14 & 22.82 & 23.18 & 22.82\\
\midrule
MultiFieldQA-zh & 67.64 & 37.95 & 50.58 & 60.51 & 64.67 & 65.12 & 64.63 & 66.93 & 64.91\\
DuReader & 13.92 & 15.86 & 15.98 & 14.96 & 14.81 & 14.44 & 14.54 & 14.52 & 16.27\\
VCSUM & 12.96 & 12.56 & 13.69 & 12.89 & 13.34 & 13.91 & 12.99 & 12.85 & 13.14\\
\midrule
MH-3 & 57.98 & 25.42 & 45.61 & 35.76 & 46.80 & 55.97 & 48.68 & 57.50 & 57.30\\
QA-8 & 49.04 & 26.81 & 40.82 & 37.67 & 42.53 & 46.58 & 44.08 & 48.68 & 48.63\\
Summ-4 & 22.44 & 19.34 & 20.95 & 20.44 & 21.61 & 22.48 & 21.24 & 21.95 & 21.54\\
\textbf{Macro} & 40.18 & 24.32 & 34.20 & 31.93 & 35.56 & 38.55 & 36.47 & \textbf{39.77} & 39.60\\
\bottomrule\end{tabular*}\par\smallskip
\begin{tabular*}{\textwidth}{@{\extracolsep{\fill}}l*{11}{r}@{}}\toprule
\multicolumn{9}{@{}l}{\textbf{1,500 tokens}} & \multicolumn{3}{c}{WriteAlign}\\
Task & Full & Raw & Long & L2 & CPC & EHPC & S-0.5 & S-8 & 0.5B & 4B & 8B\\\midrule
HotpotQA & 61.65 & 48.18 & 55.17 & 38.42 & 53.08 & 64.34 & 57.59 & 64.24 & 57.51 & 65.91 & 65.57\\
2WikiMQA & 63.95 & 48.32 & 53.78 & 37.93 & 59.47 & 62.06 & 56.47 & 63.75 & 53.27 & 63.20 & 59.41\\
MuSiQue & 48.34 & 27.66 & 29.24 & 18.51 & 37.74 & 48.02 & 36.72 & 48.89 & 34.44 & 50.20 & 47.30\\
NarrativeQA & 30.30 & 18.55 & 21.13 & 15.57 & 24.65 & 25.93 & 19.41 & 31.53 & 24.80 & 30.95 & 31.36\\
Qasper & 50.03 & 42.01 & 38.12 & 41.71 & 41.92 & 48.71 & 48.63 & 47.89 & 49.48 & 49.15 & 47.85\\
MultiFieldQA-en & 56.53 & 46.09 & 50.19 & 38.80 & 57.32 & 52.92 & 57.24 & 57.01 & 56.23 & 58.36 & 57.23\\
GovReport & 31.21 & 29.35 & 26.60 & 25.73 & 28.02 & 30.46 & 31.21 & 31.13 & 30.85 & 31.47 & 30.53\\
QMSum & 21.99 & 18.77 & 21.28 & 19.04 & 20.72 & 21.21 & 19.90 & 21.97 & 19.00 & 20.95 & 20.95\\
MultiNews & 23.60 & 23.03 & 21.91 & 22.89 & 23.04 & 23.41 & 23.68 & 23.46 & 23.19 & 23.45 & 23.29\\
\midrule
MultiFieldQA-zh & 67.64 & 49.37 & 40.95 & 45.76 & 58.18 & 66.05 & 64.94 & 66.08 & 65.45 & 67.06 & 66.52\\
DuReader & 13.92 & 15.19 & 14.76 & 15.84 & 15.82 & 14.55 & 14.47 & 14.19 & 14.96 & 14.81 & 15.81\\
VCSUM & 12.96 & 13.89 & 11.98 & 12.70 & 13.49 & 13.15 & 12.93 & 13.23 & 13.04 & 12.97 & 13.08\\
\midrule
MH-3 & 57.98 & 41.39 & 46.06 & 31.62 & 50.10 & 58.14 & 50.26 & 58.96 & 48.41 & 59.77 & 57.43\\
QA-8 & 49.04 & 36.92 & 37.92 & 31.57 & 43.52 & 47.82 & 44.43 & 49.20 & 44.52 & 49.95 & 48.88\\
Summ-4 & 22.44 & 21.26 & 20.44 & 20.09 & 21.32 & 22.06 & 21.93 & 22.45 & 21.52 & 22.21 & 21.96\\
\textbf{Macro} & 40.18 & 31.70 & 32.09 & 27.74 & 36.12 & 39.23 & 36.93 & 40.28 & 36.85 & \textbf{40.71} & 39.91\\
\bottomrule\end{tabular*}
\caption{LongBench scores with Qwen3.5-9B at three document budgets. MH-3 averages HotpotQA, 2WikiMQA, and MuSiQue. QA-8 and Summ-4 average all QA and summarization tasks, respectively. Each panel repeats the same Full Context scores. Bold marks the highest macro score among compression methods at each budget.}\label{tab:qwen35_9b_tasks}
\end{table*}

\begin{table*}[!tp]\centering\small\renewcommand{\arraystretch}{1.55}\setlength{\tabcolsep}{2pt}\captionsetup{width=.86\textwidth,font=small,skip=6pt}
\begin{tabular*}{.86\textwidth}{@{\extracolsep{\fill}}l*{8}{r}@{}}\toprule
& \multicolumn{5}{c}{\textbf{Baselines}} & \multicolumn{3}{c}{\textbf{WriteAlign}}\\
\cmidrule(lr){2-6}\cmidrule(l){7-9}
Task & \makebox[29pt][r]{L2} & \makebox[29pt][r]{CPC} & \makebox[29pt][r]{EHPC} & \makebox[29pt][r]{S-0.5} & \makebox[29pt][r]{S-8} & \makebox[29pt][r]{0.5B} & \makebox[29pt][r]{4B} & \makebox[29pt][r]{8B}\\\midrule
HotpotQA & 27.88 & 48.14 & 33.53 & 52.51 & 56.11 & 48.55 & 60.74 & 59.97\\
2WikiMQA & 22.84 & 41.36 & 38.20 & 36.68 & 42.94 & 37.69 & 54.86 & 52.88\\
MuSiQue & 11.61 & 25.70 & 14.47 & 27.01 & 31.56 & 26.10 & 41.75 & 36.11\\
NarrativeQA & 6.23 & 16.30 & 19.57 & 12.40 & 17.96 & 18.71 & 22.42 & 28.25\\
Qasper & 25.16 & 37.09 & 42.07 & 40.17 & 41.09 & 43.19 & 43.66 & 40.73\\
MultiFieldQA-en & 29.22 & 49.70 & 39.13 & 50.87 & 54.27 & 50.76 & 51.41 & 50.31\\
GovReport & 24.60 & 25.16 & 26.13 & 28.84 & 29.69 & 28.13 & 32.04 & 28.99\\
QMSum & 17.69 & 21.02 & 18.47 & 20.31 & 22.34 & 18.15 & 20.39 & 20.67\\
MultiNews & 22.71 & 21.57 & 22.14 & 23.29 & 23.75 & 22.36 & 24.93 & 24.53\\
\midrule
MultiFieldQA-zh & 28.74 & 43.03 & 55.58 & 59.58 & 58.51 & 58.09 & 60.29 & 61.31\\
DuReader & 15.20 & 14.94 & 15.61 & 17.74 & 17.12 & 18.10 & 18.77 & 21.22\\
VCSUM & 11.81 & 6.51 & 11.26 & 1.81 & 12.42 & 4.54 & 12.55 & 12.76\\
\midrule
\textbf{Macro} & 20.31 & 29.21 & 28.01 & 30.93 & 33.98 & 31.20 & 36.98 & 36.48\\
\bottomrule\end{tabular*}
\caption{Twelve-task LongBench scores with Qwen2.5-7B-Instruct at a 500-token document budget.}\label{tab:qwen_tasks_500}
\end{table*}

\begin{table*}[!tp]\centering\small\renewcommand{\arraystretch}{1.55}\setlength{\tabcolsep}{2pt}\captionsetup{width=.86\textwidth,font=small,skip=6pt}
\begin{tabular*}{.86\textwidth}{@{\extracolsep{\fill}}l*{8}{r}@{}}\toprule
& \multicolumn{5}{c}{\textbf{Baselines}} & \multicolumn{3}{c}{\textbf{WriteAlign}}\\
\cmidrule(lr){2-6}\cmidrule(l){7-9}
Task & \makebox[29pt][r]{L2} & \makebox[29pt][r]{CPC} & \makebox[29pt][r]{EHPC} & \makebox[29pt][r]{S-0.5} & \makebox[29pt][r]{S-8} & \makebox[29pt][r]{0.5B} & \makebox[29pt][r]{4B} & \makebox[29pt][r]{8B}\\\midrule
HotpotQA & 32.48 & 51.62 & 39.55 & 53.26 & 59.31 & 50.75 & 61.00 & 57.51\\
2WikiMQA & 24.77 & 42.85 & 45.90 & 45.13 & 46.73 & 47.06 & 48.70 & 47.26\\
MuSiQue & 15.60 & 29.62 & 20.68 & 35.10 & 34.31 & 29.97 & 40.09 & 36.83\\
NarrativeQA & 8.05 & 20.91 & 23.85 & 18.61 & 21.22 & 19.41 & 26.81 & 28.55\\
Qasper & 32.14 & 39.76 & 42.53 & 44.33 & 44.82 & 45.52 & 43.46 & 44.95\\
MultiFieldQA-en & 31.43 & 52.19 & 42.86 & 51.36 & 51.12 & 51.73 & 51.66 & 51.68\\
GovReport & 27.09 & 27.61 & 29.03 & 31.34 & 31.45 & 30.57 & 34.04 & 32.69\\
QMSum & 20.37 & 21.63 & 19.87 & 21.48 & 23.05 & 19.35 & 22.02 & 22.49\\
MultiNews & 24.68 & 23.35 & 23.30 & 24.17 & 24.27 & 23.48 & 25.92 & 25.26\\
\midrule
MultiFieldQA-zh & 37.37 & 49.46 & 58.19 & 61.34 & 57.46 & 60.30 & 62.55 & 61.38\\
DuReader & 16.72 & 14.50 & 17.07 & 17.30 & 16.43 & 17.58 & 17.53 & 20.06\\
VCSUM & 13.60 & 8.67 & 11.81 & 3.73 & 12.88 & 5.31 & 13.90 & 13.91\\
\midrule
\textbf{Macro} & 23.69 & 31.85 & 31.22 & 33.93 & 35.25 & 33.42 & 37.31 & 36.88\\
\bottomrule\end{tabular*}
\caption{Twelve-task LongBench scores with Qwen2.5-7B-Instruct at a 1,000-token document budget.}\label{tab:qwen_tasks_1000}
\end{table*}

\subsection{Statistical Testing}
\label{app:longbench_stats}

We pair predictions by task and example ID. Within each task, we group examples with identical source documents, yielding 1,858 clusters across 2,350 examples. For each of 10,000 bootstrap draws (seed 42), we sample clusters with replacement within each task, keeping all questions about the same document together and using the same draw for both methods. We average paired differences equally over the tasks in each comparison and report percentile 95\% intervals (Table~\ref{tab:longbench_paired}).

\newcommand{\WAgroupband}[1]{%
  \begingroup\setlength{\fboxsep}{1.6pt}%
  \makebox[0pt][l]{\colorbox{black!8}{%
    \makebox[\dimexpr\columnwidth-2\fboxsep\relax][l]{\strut\textbf{#1}}}}%
  \endgroup}
\begin{table}[!tp]
\centering\footnotesize\captionsetup{skip=6pt}
\setlength{\tabcolsep}{2pt}
\renewcommand{\arraystretch}{1.00}
\begin{tabular*}{\columnwidth}{@{\extracolsep{\fill}}rrlrr@{}}
\toprule
Budget & WA & Reference & $\Delta$ & 95\% CI\\
\midrule
\multicolumn{5}{@{}l@{}}{\WAgroupband{Qwen2.5-7B-Instruct}}\\
\addlinespace[1pt]
500 & 4B & Sentinel-8B & $+3.00$ & $[1.90,\,4.11]$\\
\addlinespace[4pt]
1,000 & 4B & Sentinel-8B & $+2.06$ & $[1.10,\,3.00]$\\
\addlinespace[4pt]
1,500 & 0.5B & Sentinel-0.5B & $-0.03$ & $[-0.91,\,0.85]$\\
 & 4B & Sentinel-8B & $-0.41$ & $[-1.27,\,0.42]$\\
 & 4B & EHPC & $+1.22$ & $[0.27,\,2.16]$\\
 & 4B & Full context & $+0.62$ & $[-0.37,\,1.59]$\\
 & 8B & Sentinel-8B & $-0.49$ & $[-1.30,\,0.31]$\\
 & 8B & EHPC & $+1.14$ & $[0.13,\,2.17]$\\
\addlinespace[2pt]
\multicolumn{5}{@{}l@{}}{\WAgroupband{DeepSeek}}\\
\addlinespace[1pt]
1,500 & 0.5B & Sentinel-0.5B & $-0.26$ & $[-1.13,\,0.63]$\\
 & 4B & EHPC & $+0.89$ & $[0.06,\,1.75]$\\
 & 8B & Sentinel-8B & $+0.35$ & $[-0.34,\,1.05]$\\
 & 8B & EHPC & $+0.55$ & $[-0.28,\,1.41]$\\
\addlinespace[2pt]
\multicolumn{5}{@{}l@{}}{\WAgroupband{Qwen3.5-9B}}\\
\addlinespace[1pt]
500 & 0.5B & Sentinel-0.5B & $+0.26$ & $[-0.84,\,1.34]$\\
 & 4B & Sentinel-8B & $+1.81$ & $[0.86,\,2.73]$\\
 & 4B & EHPC & $+9.99$ & $[8.70,\,11.32]$\\
 & 8B & Sentinel-8B & $+0.53$ & $[-0.38,\,1.45]$\\
 & 8B & EHPC & $+8.71$ & $[7.49,\,9.98]$\\
\addlinespace[4pt]
1,000 & 0.5B & Sentinel-0.5B & $+0.91$ & $[-0.08,\,1.90]$\\
 & 4B & Sentinel-8B & $+1.22$ & $[0.31,\,2.13]$\\
 & 4B & EHPC & $+7.84$ & $[6.68,\,9.05]$\\
 & 8B & Sentinel-8B & $+1.05$ & $[0.15,\,1.96]$\\
 & 8B & EHPC & $+7.67$ & $[6.45,\,8.88]$\\
\addlinespace[4pt]
1,500 & 0.5B & Sentinel-0.5B & $-0.08$ & $[-0.98,\,0.80]$\\
 & 4B & Sentinel-8B & $+0.43$ & $[-0.31,\,1.13]$\\
 & 4B & EHPC & $+1.48$ & $[0.58,\,2.35]$\\
 & 8B & Sentinel-8B & $-0.37$ & $[-1.05,\,0.31]$\\
 & 8B & EHPC & $+0.68$ & $[-0.21,\,1.58]$\\
\bottomrule
\end{tabular*}
\caption{LongBench macro score differences ($\Delta$) between WriteAlign (WA) and each reference, with paired 95\% cluster bootstrap confidence intervals. Budgets are in tokens.}\label{tab:longbench_paired}
\end{table}

At 1,500 tokens with Qwen2.5-7B-Instruct, WriteAlign-4B gains 3.45 points over Full Context on the three English multi-document QA tasks (95\% CI $[0.66,6.27]$) and 0.73 across all eight QA tasks ($[-0.73,2.16]$).

With DeepSeek, the differences between WriteAlign and Sentinel across all eight QA tasks are $+0.90$ points at 8B (95\% CI $[-0.12,1.92]$) and $-0.13$ at 0.5B ($[-1.42,1.18]$).

\hypertarget{model-scaling-and-latency}{%
\subsection{Efficiency Evaluation}\label{model-scaling-and-latency}}

\label{app:cost_bins}

Table~\ref{tab:cost_bins} reports the data in Figure~\ref{fig:cost} by input length. The 300 documents span 4,126--31,337 tokens under the Qwen2.5-7B-Instruct tokenizer, which also defines the compression budget. Full Context follows the input limits in Appendix~\ref{app:protocol}.

\begin{figure*}[!t]
\centering
\includegraphics[trim=15bp 1bp 5bp 8bp,clip,width=\textwidth]{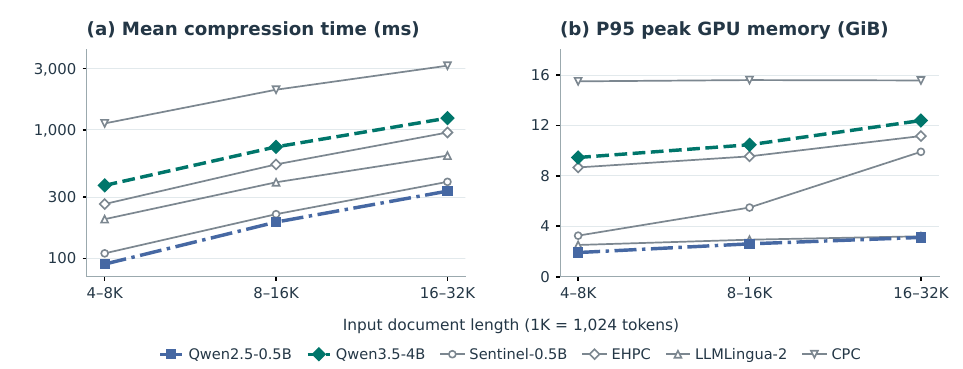}
\caption{Compressor-level latency and GPU memory consumption across input lengths. We report mean compression time (log scale) and P95 peak GPU memory, excluding reader inference, at a 1,500-token document budget. Each of the three input length bins contains 100 examples.}
\label{fig:compressor_cost_by_length}
\end{figure*}

\textbf{Reader inference.} For latency measurements, we compress one input at a time (batch size 1) and run Qwen2.5-7B-Instruct with PyTorch SDPA and KV caching on one RTX 5090. We request one new token via Hugging Face and record its arrival with a streamer. TTFT includes compression (Appendix~\ref{app:inference}) and reader inference. Speedup is the ratio of the reference method's mean TTFT to that of the evaluated method. For P95 peak memory (Figure~\ref{fig:compressor_cost_by_length}), we report the 95th smallest value among the 100 measurements per bin.

\begin{table}[!tp]
\centering\footnotesize\captionsetup{skip=6pt}
\setlength{\tabcolsep}{1pt}
\renewcommand{\arraystretch}{1.72}
\begin{tabular*}{\columnwidth}{@{\extracolsep{\fill}}lrrrrr@{}}
\toprule
 & & \multicolumn{4}{c}{\textbf{End-to-end TTFT (ms)}}\\
\cmidrule(l){3-6}
Compressor & Macro & 4--8K & 8--16K & 16--32K & Mean\\
\midrule
Full Context & 36.61 & 490.5 & 998.1 & 1753.8 & \textbf{1080.8}\\
\addlinespace[2pt]
\multicolumn{6}{@{}l@{}}{\WAgroupband{WriteAlign}}\\
\addlinespace[1pt]
Qwen2.5-0.5B & 34.96 & 225.5 & 329.8 & 471.7 & \textbf{342.3}\\
Qwen2.5-1.5B & 35.42 & 313.2 & 498.3 & 782.5 & \textbf{531.3}\\
Qwen2.5-3B & 35.52 & 429.7 & 752.8 & 1245.4 & \textbf{809.3}\\
\addlinespace[4pt]
Qwen3.5-0.8B & 35.90 & 248.7 & 364.5 & 524.6 & \textbf{379.3}\\
Qwen3.5-2B & 36.12 & 308.3 & 489.2 & 726.5 & \textbf{508.0}\\
Qwen3.5-4B & 37.23 & 504.9 & 873.7 & 1374.8 & \textbf{917.8}\\
\addlinespace[4pt]
Llama-3.2-1B & 34.86 & 276.9 & 420.9 & 643.8 & \textbf{447.2}\\
Llama-3.2-3B & 35.67 & 464.5 & 801.8 & 1301.5 & \textbf{855.9}\\
\addlinespace[2pt]
\multicolumn{6}{@{}l@{}}{\WAgroupband{Baselines}}\\
\addlinespace[1pt]
Sentinel (0.5B) & 34.99 & 285.3 & 466.8 & 555.2 & \textbf{435.8}\\
Sentinel (8B) & 37.64 & 836.7 & 1542.5 & 2419.4 & \textbf{1599.5}\\
EHPC & 36.01 & 395.4 & 675.8 & 1094.6 & \textbf{721.9}\\
LLMLingua-2 & 26.43 & 325.9 & 528.3 & 779.0 & \textbf{544.4}\\
CPC & 33.40 & 1258.2 & 2189.4 & 3294.0 & \textbf{2247.2}\\
\bottomrule
\end{tabular*}
\caption{Qwen2.5-7B-Instruct results for Figure~\ref{fig:cost} at a 1,500-token document budget. Macro covers all 2,350 LongBench examples. Mean TTFT averages 300 inputs, with 100 per length bin. WriteAlign rows identify the compressor backbone.}\label{tab:cost_bins}
\end{table}

\twocolumn[{
\begin{minipage}{\textwidth}
\captionsetup{type=table,skip=5pt}
\renewcommand{\arraystretch}{1.10}
\centering
\footnotesize
\setlength{\tabcolsep}{2pt}
\begin{tabular*}{\textwidth}{@{\extracolsep{\fill}}l*{9}{r}@{}}
\toprule
& \multicolumn{3}{c}{Qwen2.5-0.5B} & \multicolumn{3}{c}{Qwen3.5-4B} & \multicolumn{3}{c}{Llama-3.1-8B}\\
\cmidrule(lr){2-4}\cmidrule(lr){5-7}\cmidrule(l){8-10}
Task & Attn. & Magn. & WriteAlign & Attn. & Magn. & WriteAlign & Attn. & Magn. & WriteAlign\\
\midrule
HotpotQA & 63.81 & 63.81 & 62.95 & 70.04 & 70.37 & 69.79 & 68.56 & 68.30 & 71.05\\
2WikiMQA & 59.64 & 63.34 & 62.09 & 69.55 & 70.36 & 71.96 & 68.14 & 70.92 & 70.83\\
MuSiQue & 42.92 & 43.91 & 45.18 & 53.83 & 54.45 & 55.57 & 48.71 & 50.06 & 52.50\\
NarrativeQA & 28.52 & 29.30 & 28.93 & 35.00 & 36.61 & 34.49 & 35.86 & 35.65 & 34.78\\
Qasper & 48.22 & 50.37 & 48.39 & 48.58 & 49.44 & 49.87 & 48.59 & 48.67 & 49.38\\
MultiFieldQA-en & 57.46 & 58.79 & 57.20 & 58.08 & 59.18 & 59.63 & 58.14 & 57.40 & 58.69\\
GovReport & 33.72 & 34.36 & 34.13 & 34.57 & 34.65 & 34.97 & 33.21 & 33.63 & 33.46\\
QMSum & 19.67 & 19.50 & 19.65 & 22.08 & 22.10 & 21.74 & 21.64 & 22.13 & 21.68\\
MultiNews & 27.22 & 27.01 & 27.46 & 27.28 & 27.40 & 27.50 & 27.00 & 27.45 & 27.49\\
\midrule
MultiFieldQA-zh & 63.87 & 64.90 & 66.57 & 66.27 & 66.25 & 66.67 & 64.73 & 65.84 & 66.12\\
DuReader & 19.76 & 20.07 & 19.50 & 17.24 & 17.53 & 18.02 & 21.47 & 20.93 & 20.06\\
VCSUM & 14.28 & 14.23 & 14.09 & 14.00 & 13.79 & 14.32 & 14.08 & 14.43 & 14.41\\
\midrule
Macro & 39.92 & 40.80 & 40.51 & 43.04 & 43.51 & 43.71 & 42.51 & 42.95 & 43.37\\
\bottomrule
\end{tabular*}
\caption{LongBench scoring ablations with DeepSeek-V4.1-Flash-1214 at a 1,500-token document budget. Attn. and Magn. denote attention weights and write magnitude, respectively.}
\label{tab:alignment_tasks}
\end{minipage}\par\vspace{10pt}
}]

\section{Additional Analyses of Sentence Scoring}
\label{evidence-selection-analyses}
\label{app:empirical}

\subsection{Evidence Selection}
\label{scoring-controls}
\label{app:shuffle_defs}

We sample 1,000 questions from the 2WikiMQA validation set with seed 42 and evaluate all three compressors in bfloat16 on these questions. We count sentence tokens with each compressor's tokenizer and skip sentences that exceed the remaining budget. For Evidence F1 comparisons, we compute paired 95\% confidence intervals using 10,000 bootstrap resamples of questions.

\textbf{Scoring rules.} Write magnitude sums the $\ell_2$ norms of the sentence writes. Cosine only sums the absolute cosine similarities in Equation~\eqref{eq:decomposition} across heads and layers, assigning zero to zero-norm writes. For Shuffled prediction, we permute the prediction directions in Equation~\eqref{eq:rwu} across questions while keeping each question's sentence writes fixed. We average Evidence F1 over 20 permutations.

\textbf{One weight per head.} For each question and attention head, we divide the sum of absolute projections by the sum of write magnitudes across sentences. Multiplying each sentence's write magnitude by this shared weight preserves the head's total score for that question.

\textbf{Scoring controls.} The gains over attention weights are statistically significant for Qwen2.5-0.5B and Llama-3.1-8B. Against the one-weight-per-head control, only Qwen2.5-0.5B shows a statistically significant improvement.

\ReserveText{6\baselineskip}
\textbf{Projection overlap.} Among the supporting sentences selected by Top-2 positive projections, Top-1 positive projections recover only 4.10\%, 13.51\%, and 4.17\% for Qwen2.5-0.5B, Qwen3.5-4B, and Llama-3.1-8B, respectively.

\textbf{Head-wise aggregation.} Taking absolute values before summation significantly improves Evidence F1 for all three compressors (Table~\ref{tab:fixed_budget_controls}). On supporting sentences recovered by head-wise aggregation, summing signed projections cancels 83.7\%, 83.6\%, and 87.9\% of the total projection magnitude on average for Qwen2.5-0.5B, Qwen3.5-4B, and Llama-3.1-8B, respectively.

\subsection{Shuffling Prediction Alignment}
\label{app:factor_shuffling}

We shuffle prediction alignment among sentences of similar length within each question. We sort sentences by token length, break ties by source position, and form up to four approximately equal groups of at least two sentences.

Within each group, we permute the absolute cosines in Equation~\eqref{eq:decomposition} across sentences using the same permutation for all heads. We rescale each head's scores to preserve its original total whenever the shuffled total is nonzero.

We average Evidence F1 over ten random permutations per question. At a 100-token budget, shuffling reduces Evidence F1 by 2.38, 4.15, and 3.24 points for Qwen2.5-0.5B, Qwen3.5-4B, and Llama-3.1-8B, respectively. All three decreases are statistically significant.

\twocolumn[{
\begin{minipage}{\textwidth}
\captionsetup{type=table,skip=5pt}
\renewcommand{\arraystretch}{1.23}
\centering\small\setlength{\fboxsep}{2pt}
\setlength{\tabcolsep}{1.8pt}
\begin{tabular*}{\textwidth}{@{\extracolsep{\fill}}lrrrrr@{\hspace{14pt}}rrrrr@{}}
\toprule
& \multicolumn{5}{c}{\textbf{Qwen2.5-0.5B}} & \multicolumn{5}{c}{\textbf{Qwen3.5-4B}}\\
\cmidrule(lr){2-6}\cmidrule(l){7-11}
& Native & \multicolumn{2}{c}{4K window} & \multicolumn{2}{c}{8K window} & Native & \multicolumn{2}{c}{4K window} & \multicolumn{2}{c}{8K window}\\
\cmidrule(lr){2-2}\cmidrule(lr){3-4}\cmidrule(lr){5-6}\cmidrule(lr){7-7}\cmidrule(lr){8-9}\cmidrule(l){10-11}
Task & 32K & Single & Two & Single & Two & 256K & Single & Two & Single & Two\\
\addlinespace[3pt]
\multicolumn{11}{@{}l@{}}{\makebox[0pt][l]{\colorbox{black!7}{\makebox[\dimexpr\textwidth-2\fboxsep\relax][l]{\strut\textbf{Multi-document QA}}}}}\\
HotpotQA & 55.30 & 50.54 & 53.12 & 52.08 & 50.60 & 59.78 & 47.85 & 60.82 & 50.28 & 59.09\\
2WikiMQA & 45.49 & 42.75 & 40.40 & 44.15 & 46.22 & 50.07 & 46.41 & 47.62 & 48.63 & 49.06\\
MuSiQue & 32.03 & 32.06 & 32.51 & 32.81 & 30.32 & 38.42 & 38.07 & 38.18 & 35.46 & 38.38\\
DuReader & 17.90 & 18.43 & 18.77 & 18.58 & 18.94 & 18.10 & 20.48 & 17.21 & 18.72 & 17.82\\
\addlinespace[3pt]
\multicolumn{11}{@{}l@{}}{\makebox[0pt][l]{\colorbox{black!7}{\makebox[\dimexpr\textwidth-2\fboxsep\relax][l]{\strut\textbf{Single-document QA}}}}}\\
NarrativeQA & 22.70 & 20.20 & 20.89 & 21.68 & 22.95 & 26.30 & 23.02 & 26.81 & 24.70 & 27.84\\
Qasper & 43.91 & 45.29 & 44.23 & 44.34 & 44.27 & 42.63 & 44.32 & 44.25 & 44.24 & 43.75\\
MultiFieldQA-en & 53.76 & 48.29 & 52.74 & 51.10 & 52.16 & 51.24 & 49.64 & 50.57 & 48.84 & 51.94\\
MultiFieldQA-zh & 61.41 & 62.35 & 62.32 & 63.01 & 63.09 & 62.47 & 59.78 & 62.99 & 62.98 & 62.98\\
\addlinespace[3pt]
\multicolumn{11}{@{}l@{}}{\makebox[0pt][l]{\colorbox{black!7}{\makebox[\dimexpr\textwidth-2\fboxsep\relax][l]{\strut\textbf{Summarization}}}}}\\
GovReport & 31.43 & 32.89 & 33.78 & 33.18 & 33.60 & 34.20 & 33.61 & 34.07 & 33.19 & 34.36\\
QMSum & 20.51 & 21.63 & 21.70 & 21.05 & 21.23 & 23.11 & 22.97 & 22.92 & 22.84 & 22.97\\
MultiNews & 23.95 & 25.44 & 25.36 & 25.56 & 25.54 & 25.86 & 25.82 & 26.01 & 25.93 & 25.83\\
VCSUM & 11.13 & 14.50 & 14.48 & 14.51 & 14.17 & 14.57 & 14.48 & 14.42 & 14.41 & 14.32\\
\midrule
QA mean & 41.56 & 39.99 & 40.62 & 40.97 & 41.07 & 43.63 & 41.20 & 43.56 & 41.73 & 43.86\\
Summ. mean & 21.76 & 23.61 & 23.83 & 23.58 & 23.64 & 24.43 & 24.22 & 24.36 & 24.09 & 24.37\\
\textbf{Macro} & \textbf{34.96} & \textbf{34.53} & \textbf{35.02} & \textbf{35.17} & \textbf{35.26} & \textbf{37.23} & \textbf{35.54} & \textbf{37.16} & \textbf{35.85} & \textbf{37.36}\\
\midrule
Gain & & \multicolumn{2}{c}{$+0.49$} & \multicolumn{2}{c}{$+0.09$} & & \multicolumn{2}{c}{$+1.62$} & \multicolumn{2}{c}{$+1.51$}\\
\bottomrule
\end{tabular*}
\caption{LongBench scores by compressor window size. Single and Two denote single-stage and two-stage selection. Gain is the gain from two-stage selection at the same window size.}\label{tab:window_sensitivity}
\end{minipage}\par\vspace{10pt}
}]

\subsection{Window Size and Cross-Window Sentence Selection}
\label{app:window_sensitivity}

Each window induces its own prediction direction, so sentence scores may not be directly comparable across windows. We compare WriteAlign's default single-stage selection with a two-stage variant that rescores candidates under a shared prediction direction. We evaluate both variants on LongBench with Qwen2.5-7B-Instruct as the reader and a 1,500-token document budget. For both compressors, approximately 80\% of examples span multiple windows at 4K and just over half at 8K.

\textbf{Single-stage selection.} We rank all sentences by their raw WriteAlign scores across windows (Appendix~\ref{app:algorithm}).

\newpage
\textbf{Two-stage selection.} For inputs spanning multiple non-overlapping windows, we reserve space for the prompt and a 32-token margin within one window. We divide the remaining capacity equally among windows and redistribute unused quota from shorter windows. We select sentences within each window by raw WriteAlign score and concatenate them in source order. A single additional prefill scores all candidates with a shared prediction direction for the final 1,500-token selection. Inputs that fit in one window skip this step.

Two-stage selection improves macro scores for both compressors at both window sizes (Table~\ref{tab:window_sensitivity}). The gains are larger for Qwen3.5-4B, particularly on HotpotQA. With cross-window rescoring, Qwen3.5-4B achieves performance comparable to its native 256K configuration even with 4K or 8K windows.

\twocolumn[{
\begin{minipage}{\textwidth}
\captionsetup{type=table,skip=5pt}
\centering\small
\setlength{\tabcolsep}{1pt}
\renewcommand{\arraystretch}{1.26}
\begin{tabular*}{\textwidth}{@{\extracolsep{\fill}}lrrr@{\hspace{13pt}}rrr@{\hspace{13pt}}rrr@{}}
\toprule
& \multicolumn{3}{c}{\textbf{Qwen2.5-0.5B}} & \multicolumn{3}{c}{\textbf{Qwen3.5-4B}} & \multicolumn{3}{c}{\textbf{Llama-3.1-8B}}\\
\cmidrule(lr){2-4}\cmidrule(lr){5-7}\cmidrule(l){8-10}
\makebox[88pt][l]{Scoring rule} & Correct & Incorrect & All & Correct & Incorrect & All & Correct & Incorrect & All\\
\midrule
Questions ($N$) & 320 & 680 & 1,000 & 638 & 362 & 1,000 & 583 & 417 & 1,000\\
\midrule
Attention weights & 30.34 & 26.89 & 27.99 & 44.58 & 43.00 & 44.01 & 44.42 & 38.50 & 41.95\\
Write magnitude & 33.49 & 26.62 & 28.82 & 43.40 & \textbf{43.81} & 43.55 & 49.23 & 41.69 & 46.08\\
Cosine only & 28.29 & 19.19 & 22.10 & 33.45 & 24.12 & 30.07 & 32.43 & 24.61 & 29.17\\
Shuffled prediction & 32.55 & 26.21 & 28.24 & 43.11 & 41.97 & 42.70 & 48.00 & 41.76 & 45.40\\
One weight per head & 35.70 & 27.22 & 29.93 & 43.77 & 43.11 & 43.53 & 50.17 & 43.40 & 47.35\\
\midrule
WriteAlign & \textbf{38.37} & \textbf{28.05} & \textbf{31.35} & \textbf{45.45} & 42.01 & \textbf{44.21} & \textbf{50.90} & \textbf{43.51} & \textbf{47.82}\\
\bottomrule
\end{tabular*}
\caption{Evidence F1 on 2WikiMQA at 100 tokens, grouped by compressor answer correctness. Bold marks the highest score in each column.}
\label{tab:answer_correctness}
\end{minipage}
\par\vspace{15pt}
\begin{minipage}{\textwidth}
\captionsetup{type=table,skip=5pt}
\centering\small
\setlength{\tabcolsep}{1pt}
\renewcommand{\arraystretch}{1.26}
\begin{tabular*}{\textwidth}{@{\extracolsep{\fill}}llr@{\hspace{4pt}}rr@{\hspace{4pt}}rr@{\hspace{4pt}}r@{}}
\toprule
Control & Answer group & \multicolumn{2}{c}{\textbf{Qwen2.5-0.5B}} & \multicolumn{2}{c}{\textbf{Qwen3.5-4B}} & \multicolumn{2}{c}{\textbf{Llama-3.1-8B}}\\
\cmidrule(lr){3-4}\cmidrule(lr){5-6}\cmidrule(l){7-8}
Write magnitude & Correct & $+4.88$ & \textcolor{black!75}{$[2.82,6.95]$} & $+2.05$ & \textcolor{black!75}{$[0.73,3.40]$} & $+1.67$ & \textcolor{black!75}{$[0.33,3.00]$}\\
 & Incorrect & $+1.43$ & \textcolor{black!75}{$[0.10,2.77]$} & $-1.80$ & \textcolor{black!75}{$[-3.70,0.05]$} & $+1.82$ & \textcolor{black!75}{$[0.19,3.47]$}\\
 & All & $+2.53$ & \textcolor{black!75}{$[1.40,3.65]$} & $+0.66$ & \textcolor{black!75}{$[-0.44,1.77]$} & $+1.74$ & \textcolor{black!75}{$[0.70,2.79]$}\\
\addlinespace[2pt]
 & \emph{Difference} & $+3.45$ & \textcolor{black!75}{$[0.96,5.91]$} & $+3.85$ & \textcolor{black!75}{$[1.51,6.20]$} & $-0.15$ & \textcolor{black!75}{$[-2.31,1.98]$}\\
\midrule
Shuffled prediction & Correct & $+5.82$ & \textcolor{black!75}{$[3.98,7.74]$} & $+2.34$ & \textcolor{black!75}{$[1.19,3.51]$} & $+2.90$ & \textcolor{black!75}{$[1.68,4.12]$}\\
 & Incorrect & $+1.84$ & \textcolor{black!75}{$[0.74,2.97]$} & $+0.04$ & \textcolor{black!75}{$[-1.60,1.59]$} & $+1.75$ & \textcolor{black!75}{$[0.28,3.23]$}\\
 & All & $+3.11$ & \textcolor{black!75}{$[2.13,4.08]$} & $+1.51$ & \textcolor{black!75}{$[0.58,2.46]$} & $+2.42$ & \textcolor{black!75}{$[1.49,3.37]$}\\
\addlinespace[2pt]
 & \emph{Difference} & $+3.98$ & \textcolor{black!75}{$[1.83,6.23]$} & $+2.30$ & \textcolor{black!75}{$[0.37,4.36]$} & $+1.15$ & \textcolor{black!75}{$[-0.79,3.04]$}\\
\bottomrule
\end{tabular*}
\caption{WriteAlign gains over each control in Table~\ref{tab:answer_correctness} with paired 95\% bootstrap confidence intervals. Difference compares gains on correct and incorrect answers (correct minus incorrect).}
\label{tab:answer_gains}
\end{minipage}
\par\vspace{15pt}
\begin{minipage}{\textwidth}
\captionsetup{type=table,skip=5pt}
\centering\small
\setlength{\tabcolsep}{1pt}
\renewcommand{\arraystretch}{1.26}
\begin{tabular*}{\textwidth}{@{\extracolsep{\fill}}lrrr@{\hspace{13pt}}rrr@{\hspace{13pt}}rrr@{}}
\toprule
& \multicolumn{3}{c}{\textbf{Qwen2.5-0.5B}} & \multicolumn{3}{c}{\textbf{Qwen3.5-4B}} & \multicolumn{3}{c}{\textbf{Llama-3.1-8B}}\\
\cmidrule(lr){2-4}\cmidrule(lr){5-7}\cmidrule(l){8-10}
\makebox[88pt][l]{Measure} & Correct & Incorrect & All & Correct & Incorrect & All & Correct & Incorrect & All\\
\midrule
Changed (\%) & 55.94 & 56.32 & 56.20 & 50.78 & 49.72 & 50.40 & 48.03 & 52.76 & 50.00\\
Recovered & 72 & 113 & 185 & 100 & 46 & 146 & 103 & 88 & 191\\
Displaced & 26 & 77 & 103 & 57 & 59 & 116 & 73 & 56 & 129\\
\midrule
Net & $+46$ & $+36$ & $+82$ & $+43$ & $-13$ & $+30$ & $+30$ & $+32$ & $+62$\\
\bottomrule
\end{tabular*}
\caption{Changes in sentence selection from write magnitude to WriteAlign. Changed is the percentage of questions with different selections. Recovered and Displaced count supporting sentences gained and lost.}
\label{tab:selection_changes}
\end{minipage}\par\vspace{10pt}
}]

\subsection{Prediction Alignment and Answer Correctness}
\label{app:answer_correctness}

For the 1,000 questions in Appendix~\ref{app:shuffle_defs}, each compressor greedily generates up to 64 tokens using the original compression prompt and full context. We use DeepSeek-V4.1-Flash to assess semantic equivalence between the generated and reference answers. We use these answers only to group questions by correctness. Sentence selection uses the prediction direction from prefill.

\newpage
\textbf{Answer correctness and alignment gains.} We test whether the gains from prediction alignment differ between correctly and incorrectly answered questions (Table~\ref{tab:answer_gains}). For both Qwen compressors, the gains are significantly larger on correctly answered questions relative to both write magnitude and shuffled prediction. Neither comparison shows a statistically significant difference for Llama-3.1-8B.

\end{document}